\documentclass[journal,twoside,web]{ieeecolor}
\definecolor{subsectioncolor}{rgb}{0,0,0}
\makeatletter
\def\ps@titlepagestyle{\def\@oddfoot{}\def\@evenfoot{}%
  \def\@oddhead{\hfil\scriptsize\textsf{\thepage}}\def\@evenhead{\scriptsize\textsf{\thepage}\hfil}}
\makeatother
\usepackage[T1]{fontenc}
\usepackage{amsmath,amssymb,graphicx,booktabs,array,cite,microtype}
\usepackage{newtxtext,newtxmath}
\usepackage{algorithm,algpseudocode}
\usepackage{xcolor,listings,upquote,multicol}
\usepackage{tcolorbox}
\tcbuselibrary{listings,breakable,skins}
\usepackage[hidelinks]{hyperref}
\usepackage{balance,needspace}
\newcommand{\doi}[1]{\href{https://doi.org/#1}{\nolinkurl{#1}}}
\makeatletter
\providecommand{\bstctlcite}[1]{\if@filesw\immediate\write\@auxout{\string\citation{#1}}\fi}
\makeatother
\hypersetup{pdftitle={SchedAgent: Towards Closing Long-Standing Open Instances in Job Shop Scheduling with LLM Agents},pdfauthor={Kuan Xu, Ni Zhang, Zhiguang Cao}}
\definecolor{subsectioncolor}{rgb}{0,0,0}
\definecolor{nblue}{rgb}{0,0.263,0.576}
\definecolor{mblue}{rgb}{0.075,0.541,0.855}
\newcommand{\inst}[1]{\texttt{#1}}
\algrenewcommand\algorithmicrequire{\textbf{Input:}}
\algrenewcommand\algorithmicensure{\textbf{Output:}}
\newcommand{\listingfont}{\fontencoding{T1}\fontfamily{zi4}\fontsize{8.5}{10}\selectfont}
\lstdefinestyle{transcript}{
  basicstyle=\listingfont,
  upquote=true, columns=fullflexible, keepspaces=true, showstringspaces=false,
  breaklines=true, breakatwhitespace=true, breakindent=1em, tabsize=4,
  aboveskip=0pt, belowskip=0pt
}
\lstdefinestyle{prompt}{
  style=transcript,
  moredelim=[l][\bfseries\color{blue!55!black}]{\#\ },
  moredelim=[l][\bfseries\color{teal!60!black}]{\#\#\ }
}
\tcbset{paper listing/.style={
  enhanced, breakable, lines before break=5, listing only,
  colframe=black!35, boxrule=0.45pt, arc=1.5mm, boxsep=0pt,
  left=9pt, right=9pt, top=6pt, bottom=6pt,
  lefttitle=9pt, toptitle=4pt, bottomtitle=4pt,
  coltitle=black, fonttitle=\normalfont\small\bfseries,
  before skip=6pt, after skip=8pt,
  title={Listing~\thelstlisting\quad #1},
  title after break={Listing~\thelstlisting\quad #1 \textnormal{(continued)}}
}}
\newtcblisting[use counter*=lstlisting]{promptsample}[2]{
  paper listing={#1}, lines before break=3, label={#2}, colback=blue!2!white, colbacktitle=blue!5!white,
  listing options={style=prompt}
}

\newcommand{\promptsection}[1]{\Needspace{8\baselineskip}\subsection{#1}}
\begin{document}
\title{SchedAgent: Towards Closing Long-Standing Open Instances in Job Shop Scheduling with LLM Agents}
\author{Kuan Xu, Ni Zhang, and Zhiguang Cao\thanks{Kuan Xu, Ni Zhang, and Zhiguang Cao are with the School of Computing and Information Systems, Singapore Management University, Singapore 178902 (e-mail: kuanxu@smu.edu.sg).}\endgraf}
\markboth{Xu \MakeLowercase{\textit{et al.}}}{SchedAgent: Towards Closing Long-Standing Open Instances in Job Shop Scheduling with LLM Agents}
\bstctlcite{IEEEtran:BSTcontrol}
\IEEEaftertitletext{\vspace{-16pt}}
\maketitle

\begin{abstract}
Job shop and flexible job shop scheduling underlie production planning in discrete manufacturing, yet even extensively studied benchmarks retain long-standing gaps between the best known schedules and proven lower bounds. These gaps limit how precisely industrial scheduling software can be assessed. Large language model agents can write and run programs to narrow them, but many runs fail, and the failures differ in what they rule out. This article presents SchedAgent, an industrial informatics workflow in which agents develop programs for better schedules and stronger lower bounds under human-defined objectives and computing budgets. Each run is recorded with its outcome and the decisions that it held fixed, which together determine what the next experiment must reopen and whether a bound may change. An independent certification layer checks every schedule and proof before it enters the record. Starting from a frozen snapshot of 150 open benchmark instances, SchedAgent produced 70 strictly better schedules and 25 strictly stronger lower bounds and closed 10 flexible job shop instances, whose schedules now match a valid lower bound. On all 10 Taillard instances with one million operations, it improved both bounds and reduced the optimality gap by 10.3\% to 13.0\%. The workflow also carried over to sequence-dependent setup times, where two agents closed all 9 open instances of the SDST-HUdata benchmark.
\end{abstract}


\section{Introduction}
\IEEEPARstart{S}{cheduling} decides when and where each operation of a production order is processed. As a core function of smart manufacturing, it determines throughput, lead time, and machine utilization~\cite{gaoreview,parente}. The job shop scheduling problem (JSP) models make-to-order shops in which every job visits a fixed sequence of machines. The flexible job shop scheduling problem (FJSP) adds routing flexibility: each operation can be processed by any machine in an eligible set, as in machining centers, work centers with parallel resources, and semiconductor fabrication~\cite{monch,brandimarte}. Both problems are strongly NP-hard, so industrial advanced planning and scheduling systems rely on heuristics, metaheuristics, constraint programming (CP)~\cite{dacol}, and, increasingly, learned dispatching policies~\cite{l2d,song2023,yuan2026}.

Public benchmarks are the common yardstick for such software, yet on many classical instances the best known schedule and the best lower bound have not met for decades~\cite{taillard,demirkol}. Suppose the best schedule finishes one time unit above a valid lower bound. The gap closes either when a schedule finishes one unit earlier or when a proof shows that no such schedule exists. Both tasks concern the same target makespan but can require very different algorithms. For practitioners, such gaps bound how precisely the optimality loss of a deployed scheduler can be quantified, and a certified optimum provides a key reference for testing commercial and in-house solvers.

Program search guided by large language models (LLMs) has recently produced new results on open mathematical and algorithmic problems~\cite{fun,alphaevolve}. Open scheduling benchmarks are a natural target for a similar approach, because the objective is precise and a claimed schedule or proof can be checked. They are also demanding, because many runs fail and the failures differ in meaning. A failed search may rule out one machine assignment, rule out every schedule at the target, or leave the question entirely open. An agent that confuses these cases either repeats hopeless experiments or claims a bound that it has not proved.

Existing LLM-based methods for algorithm design couple program generation with executable evaluation~\cite{fun,eoh,zhang2026AutoKT,zhu2026autoseco}. For scheduling, LLMs have designed heuristics for dynamic flexible shops~\cite{huang,awmp} and neighborhood search for shops with setup times~\cite{ns4s}, and agentic systems replay past search trajectories~\cite{dream} or evolve complete solvers~\cite{epicco}. These approaches mainly guide the search by a score, such as solution quality, and in scheduling they target better schedules rather than lower bounds. In industrial use, however, a result is valuable only if it can be audited: a claimed schedule must satisfy every shop constraint, and a claimed lower bound must hold for the complete instance rather than for a restricted routing or neighborhood. This article therefore asks how LLM agents can narrow the optimality gap from both sides while keeping every reported improvement verifiable.

We address this question with \emph{SchedAgent}, a workflow in which LLM agents develop scheduling algorithms in parallel, one agent for each combination of problem class and bound direction. Its central idea is to record every run with its scope, that is, the decisions that it held fixed, so that each outcome is used only as far as its evidence reaches. The agents can draw on local search over routing and sequencing decisions~\cite{mast,nowicki}, on CP for complete job shops~\cite{dacol}, and on exact feasibility checks, and they can change the formulation or write specialized search code. An independent certification layer decides which results enter the record. The main contributions are as follows.
\begin{enumerate}
\item We design SchedAgent as an industrial informatics workflow that organizes LLM agents by problem class and bound direction, shares accepted bounds and evidence among them, and separates algorithm discovery from the independent certification of schedules and proofs.
\item We formalize a scope-aware model of experimental evidence. It distinguishes verified schedules, exclusions of limited scope, full exclusions, and timeouts, and it specifies which decisions a failed run forces the next experiment to reopen and when exclusions add up to a bound. An idle budget at the target horizon links constructive search and infeasibility proofs.
\item Starting from a frozen snapshot of 150 open instances, SchedAgent produced 70 strictly better schedules and 25 strictly stronger lower bounds, closed ten FJSP instances, improved 13 public upper bounds on the Taillard and Demirkol benchmarks, and improved both bounds on all ten industrial-size Taillard instances with one million operations. For the FJSP with sequence-dependent setup times (FJSP-SDST), two agents closed all nine open SDST-HUdata instances.
\item Case studies show how the type of an outcome shaped the next algorithm. Examples are a failed machine assignment reused as a soft guide and a limit on cumulative setup time that serves both search and proofs.
\end{enumerate}

The rest of this article is organized as follows. Section~\ref{sec:related} reviews related work. Section~\ref{sec:problem} defines the problems and the criteria for closing an instance. Section~\ref{sec:framework} presents the workflow and its evidence model. Sections~\ref{sec:setup} and \ref{sec:results} describe the experimental setup and report what SchedAgent obtained, and Section~\ref{sec:cases} shows how the outcomes of individual runs led to these results. Section~\ref{sec:discussion} discusses the findings and concludes the article.

\section{Related Work}\label{sec:related}
\subsection{Exact and Heuristic Methods for Shop Scheduling}
Research on the JSP has produced strong local search methods built on critical-block neighborhoods, most prominently tabu search~\cite{nowicki}, and these ideas extend to the FJSP through neighborhoods that move operations between machines~\cite{mast,hurink,brandimarte}. Swarm intelligence and evolutionary algorithms form another large family~\cite{gaoreview}, and several of them have set new records on standard JSP and FJSP sets~\cite{mae,pmaedc,hgtsa}. Li \emph{et al.}~\cite{htsfp} combined hash-based tabu search with frequent pattern mining to improve upper bounds on classical JSP instances. On the exact side, CP solvers now handle industrial-size job shops~\cite{dacol}, and CP-based procedures have raised lower bounds on open instances~\cite{cpbounds,heinz}. Online records such as Optimizizer~\cite{opt} track the best known bounds for the Taillard~\cite{taillard} and Demirkol~\cite{demirkol} sets. These methods are designed by human experts, and, apart from complete CP solvers, each typically targets one bound direction.

\subsection{Learning-Based Scheduling}
Deep reinforcement learning (DRL) has become a popular way to learn dispatching policies that construct schedules quickly. Zhang \emph{et al.}~\cite{l2d} learned priority dispatching rules for the JSP with graph neural networks, and Song \emph{et al.}~\cite{song2023} extended this approach to the FJSP with a heterogeneous graph representation of operations and machines. Learned improvement heuristics iteratively refine complete schedules~\cite{memfjsp}. In industrial settings, hierarchical DRL with heterogeneous graph neural networks has been applied to dynamic scheduling of hot rolling production~\cite{yuan2026}, graph attention networks have handled machine breakdowns and stochastic job arrivals~\cite{liu2024}, and distributed DRL has scheduled services in cloud manufacturing in real time~\cite{zhang2022}. Learned policies are fast and can generalize to larger instances, but they do not certify optimality and rarely improve the best known bounds of hard benchmarks.

\subsection{LLM-Driven Algorithm Design and Agents}
FunSearch~\cite{fun} pairs LLM program generation with executable evaluation, and Evolution of Heuristics (EoH)~\cite{eoh} evolves heuristic descriptions together with their code. AlphaEvolve~\cite{alphaevolve} pairs a coding agent with automated evaluators to improve algorithms and mathematical constructions. For scheduling, Huang \emph{et al.}~\cite{huang} evolved dispatching heuristics for dynamic flexible shops with textual gradients, Yu \emph{et al.}~\cite{yu2026} generated perturbation operators with LLMs inside a critical-path local search for assembly job shops, and NS4S~\cite{ns4s} designed neighborhood search operators, including for shops with sequence-dependent setup times. Dream-COP~\cite{dream} guides algorithm discovery with replayed search trajectories, and EpicCO~\cite{epicco} evolves complete solvers with LLM agents. These frameworks are mainly guided by a score, and those for scheduling focus on better schedules. SchedAgent differs in three respects: it pursues lower bounds and closures as well as schedules, it conditions the next experiment on the scope of the previous outcome, and it admits a lower bound only after a separate check that the proof covers the full instance.

\begin{figure*}[t]
\centering
\includegraphics[width=\textwidth]{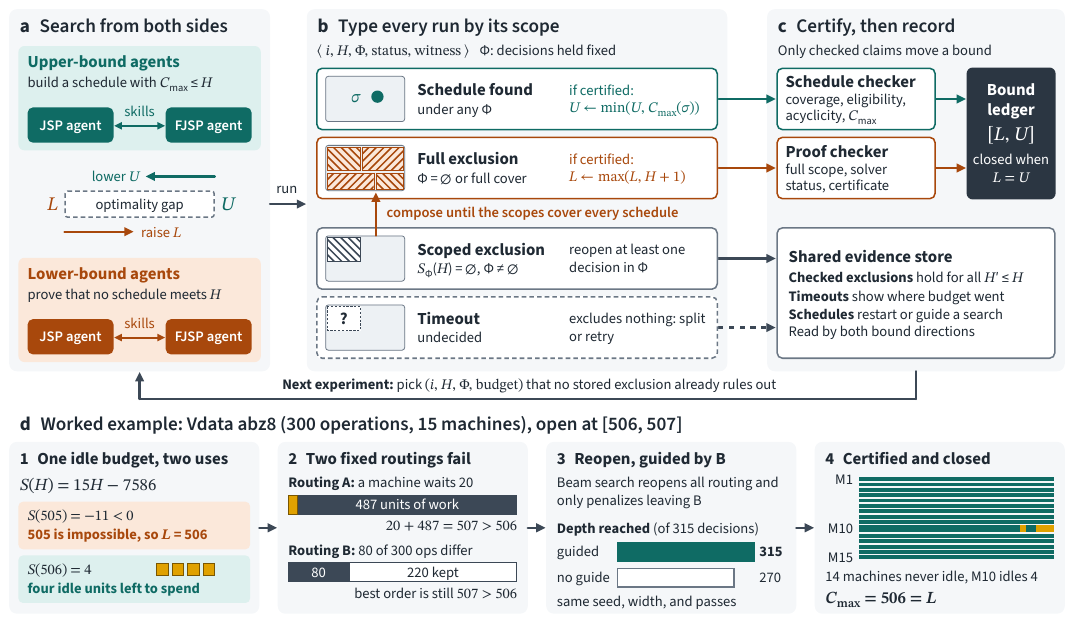}
\caption{The SchedAgent framework. (a) Agents for the two bound directions. (b) Outcome types of a run; hatching marks excluded schedules. (c) Certification and shared records. (d) Worked example on Vdata abz8 (Section~\ref{sec:abz8}); gold marks idle time, widened on M10 for visibility.}
\label{fig:arch}
\end{figure*}

\section{Problem Formulation and Certification}\label{sec:problem}
\subsection{Job Shop and Flexible Job Shop Scheduling}
A job is an ordered chain of nonpreemptive operations. Each operation $o$ uses one machine $m$ from an eligible set $M_o$ for $p_{om}$ consecutive time units. Machines process at most one operation at a time. The JSP fixes each machine ($|M_o|=1$), whereas the FJSP also requires assignment decisions. We minimize the completion time of the last operation, the makespan $C_{\max}$. All processing times are integral. For any feasible assignment and machine order, earliest starts on the precedence graph yield an integral schedule, so the optimal makespan is an integer.

In many plants, the changeover between two jobs on a machine, such as cleaning, retooling, or a die change, depends on which job came before~\cite{allahverdi}. In Section~\ref{sec:sdst}, we extend the FJSP with such sequence-dependent setup times (FJSP-SDST). If operation $b$ follows operation $u$ of its job and operation $a$ on its machine, it starts no earlier than $\max\{C_u,\,C_a+s_{ab}\}$, where $C_u$ and $C_a$ are completion times and $s_{ab}$ is the setup time from the job of $a$ to the job of $b$. A machine may perform the setup before the job arrives, and the first operation on a machine needs no setup.

\subsection{Bounds and Closure}
Let $L\le C^*\le U$ bound the optimal makespan $C^*$, and let $H$ denote a target makespan, called the horizon. An instance is closed when $L=U$, that is, when a verified schedule meets a valid lower bound. The two bounds need different evidence.

An upper bound (UB) requires one feasible schedule. Given an assignment and machine orders, the checker first verifies operation coverage and machine eligibility. It then adds machine arcs to the job precedences, lengthened by setup times where they apply, rejects cycles, and recomputes the longest path with the selected durations.

A lower bound (LB) requires a proof about all schedules. Since the optimum is an integer, excluding every schedule with $C_{\max}\le H$ gives $L\ge H+1$. Excluding only a fixed assignment, a prefix, or a neighborhood can guide the search but leaves other schedules possible (Section~\ref{sec:scope}). The same difference matters in industrial use: a schedule released to the shop floor must pass the plant's constraint checks, whereas a claim of optimality must cover all feasible schedules.

\Needspace{6\baselineskip}
\section{The SchedAgent Framework}\label{sec:framework}
SchedAgent follows one principle: no conclusion drawn from a run may go beyond what the run has shown. This section first describes the workflow that enforces this principle and the research loop of each agent. It then defines the types of evidence and an idle budget that links the two directions.

\subsection{System Architecture}
Fig.~\ref{fig:arch} shows how SchedAgent turns program runs into certified bounds. One LLM agent works on each combination of problem class and bound direction, four in the main study (Fig.~\ref{fig:arch}(a)). Upper-bound agents try to build a schedule that finishes by a target horizon $H$, and lower-bound agents try to prove that none exists, so the two directions narrow the optimality gap from opposite sides. The agents start from the benchmark instances and a frozen snapshot of the public bounds, and they write and execute solver code.

Every run is recorded together with the decisions that it held fixed. Its outcome belongs to one of four types (Fig.~\ref{fig:arch}(b)), which Section~\ref{sec:scope} defines, and the type determines whether a bound may change (Fig.~\ref{fig:arch}(c)). Schedules and full exclusions claim a bound, whereas scoped exclusions and timeouts do not. All runs are kept in a shared \emph{evidence store}.

Each claimed bound passes to the \emph{certification layer}, which checks it independently before the shared \emph{bound ledger} changes. For a solver result, the check asks whether the model covers the complete instance and whether the solver terminated with an infeasibility status. For a certificate, it covers the numerical inequalities and the mapping from the instance to the relaxation. If the check itself times out, the bound remains pending.

The evidence store shapes the next experiment in two ways. It rules out options, because the agent can skip a case that a stored exclusion already covers. It also supplies material: a feasible schedule provides orders for a new search, a partial assignment suggests where to start constructing another schedule, and a numerical certificate initializes an attempt at a more ambitious horizon. A new schedule must still satisfy the original constraints, and a new certificate must hold at the new horizon. Fig.~\ref{fig:arch}(d) follows one instance through these steps.

For provenance, the framework archives the inputs, code version, seed, configuration, solver status, and output of every producing run, and it distinguishes the incumbent that initialized a run from the earlier benchmark value. Each reported improvement can thus be traced and replayed, even if the producing run was only the last step of a longer sequence. In an industrial setting, only certified results would flow to downstream planning and execution systems.

\subsection{Research Loop of an Agent}
Within its problem class and bound direction, each agent selects targets and methods, writes and runs programs, inspects the outputs, and decides what to change. It can vary the algorithm and the budget by instance.

\begin{figure}[t]
\centering
\includegraphics[width=\columnwidth]{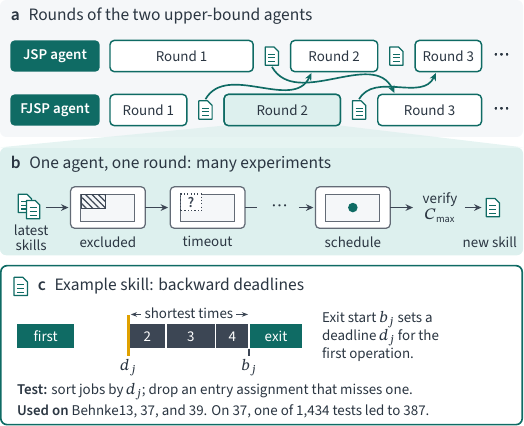}
\caption{Rounds and skills in the upper-bound direction. (a) Rounds of the two agents; arrows show the skills that a round starts from. (b) Experiments within one round. (c) An example skill.}
\label{fig:loop}
\end{figure}

Three terms describe this work. An \emph{experiment} is the agent's choice of an instance, a target horizon, the decisions to hold fixed, a method, and a budget. A \emph{run} executes the program for this experiment and has one outcome. A \emph{round} (Fig.~\ref{fig:loop}) is a series of experiments that ends with the verification of a schedule (UB) or the check of a proof (LB). After each round, the agent summarizes what it learned in a \emph{skill}, a note that later programs can use, such as the backward deadlines of Section~\ref{sec:behnke}. Skills stay within one bound direction, where the agent for the other problem class can also read them. Algorithm~\ref{alg:loop} summarizes the research loop.

\begin{algorithm}[t]
\caption{Research loop of one SchedAgent agent}
\label{alg:loop}
\small
\begin{algorithmic}[1]
\Require direction $d$ (problem class, bound), instructions $B_d$, budget $T_d$, ledger $\Lambda$, evidence store $\mathcal{E}$, skills $K_d$, peer skills $K_{\bar d}$
\While{budget $T_d$ remains and open targets exist in $\Lambda$}
  \State using $K_d\cup K_{\bar d}$ and $\mathcal{E}$, select target $i$, horizon $H$, fixed decisions $\Phi$, method, and budget not ruled out by an exclusion in $\mathcal{E}$
  \State write or revise program; run it on instance $i$ at $H$ under $\Phi$
  \If{a schedule $\sigma$ is returned}
    \State certify $\sigma$ (coverage, eligibility, acyclicity, $C_{\max}$)
    \If{certified \textbf{and} $C_{\max}(\sigma)<U_i$} $U_i\gets C_{\max}(\sigma)$ \EndIf
  \ElsIf{a full exclusion of $H$ is claimed}
    \State check scope ($\Phi=\emptyset$ or full cover), solver status, certificate
    \If{all checks pass} $L_i\gets\max(L_i,H+1)$ \Else{} mark pending \EndIf
  \EndIf
  \State add the run, with its scope and status, to $\mathcal{E}$; derive decisions to reopen
  \If{$L_i=U_i$} mark $i$ closed in $\Lambda$ \EndIf
  \State at round end, summarize work into skill $K_d$
\EndWhile
\end{algorithmic}
\end{algorithm}

\subsection{Scope of Evidence and the Next Experiment}\label{sec:scope}
A failed run can mean very different things. On Vdata abz8, open at $[506,507]$, the FJSP upper-bound agent fixed a machine assignment (routing) for which every sequence takes at least 507. This result does not show that 506 is impossible. It does show that no sequencing heuristic can succeed while the assignment stays fixed, so at least one operation must move to another machine. Had the solver merely timed out, another sequence for the same assignment might still have reached 506. The next experiment thus depends on what the run held fixed and on how it ended, and both must be recorded.

We therefore attach to every run the set $\Phi$ of decisions that it held fixed, such as a machine assignment, a schedule prefix, or a neighborhood of an incumbent; $\Phi=\emptyset$ denotes the complete instance. Let $\mathcal{S}_\Phi(H)$ be the set of schedules that respect every decision in $\Phi$ and finish by $H$. The record of a run is $\langle i,H,\Phi,\text{status},\text{witness}\rangle$, where $i$ is the instance and the witness is the schedule or certificate that supports the outcome, if there is one. The outcome belongs to one of four types (Fig.~\ref{fig:arch}(b)), and each supports a different conclusion.

First, a \emph{schedule} $\sigma$ \emph{found} under any $\Phi$ gives, once verified, the bound $U\le C_{\max}(\sigma)$. A schedule that does not improve the incumbent leaves $U$ unchanged but can still start another search (Section~\ref{sec:dmu}).

Second, a \emph{scoped exclusion} is a proof that $\mathcal{S}_\Phi(H)=\emptyset$ for some $\Phi\neq\emptyset$. It excludes only the schedules that respect $\Phi$:
\begin{equation}
 \mathcal{S}_\Phi(H)=\emptyset\;\Longrightarrow\;\mathcal{S}_\emptyset(H)\subseteq\bigcup_{\phi\in\Phi}\{\sigma:\sigma\text{ violates }\phi\}.\label{eq:scope}
\end{equation}
The next attempt at $H$ must therefore reopen at least one decision in $\Phi$ (Sections~\ref{sec:abz8} and \ref{sec:behnke}). Since $\mathcal{S}_\Phi(H')\subseteq\mathcal{S}_\Phi(H)$ for $H'\le H$, it also holds at every smaller horizon.

Third, a \emph{full exclusion} covers every schedule and yields the global bound $L\ge H+1$. It arises directly when $\Phi=\emptyset$, or by composing scoped exclusions whose scopes $\Phi_1,\dots,\Phi_K$ leave no schedule out:
\begin{equation}
 \left.\begin{aligned}
 &\mathcal{S}_\emptyset(H)\subseteq\textstyle\bigcup_{k=1}^{K}\mathcal{S}_{\Phi_k}(H)\\
 &\mathcal{S}_{\Phi_k}(H)=\emptyset,\quad k=1,\dots,K
 \end{aligned}\right\}\;\Longrightarrow\;L\ge H+1.\label{eq:cover}
\end{equation}
The coverage condition needs its own argument, for example that the scopes enumerate every machine assignment (Section~\ref{sec:labels}). Without it, scoped exclusions direct the search but prove no bound (Section~\ref{sec:pricing}).

Fourth, a \emph{timeout} leaves $\mathcal{S}_\Phi(H)$ undecided and excludes nothing, although it can show where the solver spent its budget. The agent can retry the run or split it (Section~\ref{sec:pricing}).

The same distinctions define the acceptance rule for lower bounds: fixing a routing, a machine order, or a neighborhood cannot alone prove a global bound, and a timeout is not a proof of infeasibility.

\subsection{An Idle Budget for Both Directions}\label{sec:budget}
The two bound directions meet at the target horizon. For an upper-bound search, the smallest strict improvement on an incumbent $U$ is a schedule of length at most $U-1$; for a lower-bound search, the first useful test is often whether the bound $L$ can be attained. The two targets coincide when $U-L=1$, and a constructive search and an exact decision procedure answer the same question from opposite sides.

At a given horizon, both directions also share one budget of idle time. Define the minimum workload $W=\sum_o\min_{m\in M_o}p_{om}$ and let $M$ be the number of machines. At horizon $H$, the idle budget is
\begin{equation}
 S(H)=MH-W.\label{eq:slack}
\end{equation}
A feasible schedule must pay for all idle time, including terminal idle, and any processing above the minimum durations from this budget. When durations are independent of assignment, the total idle time up to $H$ is exactly $S(H)$. A negative value of $S(H)$ excludes $H$ immediately.

For construction, a partial schedule that has spent more than $S(H)$ on irrevocable gaps cannot be extended to $H$. For a proof, consider two disjoint windows at the start and end of the horizon. If every complete schedule would incur at least $I_1$ and $I_2$ idle units in the respective windows, then $I_1+I_2>S(H)$ excludes the horizon. These minima require a complete argument over the window configurations, not a beam search. Sections~\ref{sec:abz8} and \ref{sec:pricing} show both uses.

\section{Experimental Setup}\label{sec:setup}
\subsection{Benchmarks and Reference Snapshot}
We froze the public benchmark records in JSPLib~\cite{jsplib} and FJSPLib~\cite{fjsplib} before our experiments.\footnote{The snapshot dates from October 17, 2026 (UTC+8).} The snapshot contains 376 JSP and 336 FJSP instances, of which 91 and 59, respectively, were open, that is, had a positive gap between the best known bounds. Table~\ref{tab:bench} lists these 150 instances by dataset, with the changes reported in Section~\ref{sec:results}. The JSP set includes the Taillard instances~\cite{taillard}, their extension by Da Col and Teppan~\cite{dctgen} up to one million operations ($1000\times1000$), the Demirkol instances~\cite{demirkol}, and those of Storer, Wu, and Vaccari (SWV). We call the first two groups Taillard instances; DCT is a known-optimum instance from~\cite{dctgen}. The FJSP set includes the Brandimarte~\cite{brandimarte}, Hurink~\cite{hurink}, Dauzère-Pérès and Paulli (DPP), and Behnke and Geiger~\cite{behnke} work-center instances, whose structure of entry centers, intermediate stages, and exit centers resembles multistage production lines. We do not count results that merely match or fall short of values reported publicly before the snapshot date but not yet entered in the records. This rule excludes our results on Mk13, which had just been closed, and our schedules for Behnke60 and DMU16. The one exception is DCT, for which a reported optimum could not be reproduced (Section~\ref{sec:large}).

\begin{table}[t]
\caption{Open Instances and Verified Changes by Dataset}
\label{tab:bench}
\centering\footnotesize
\setlength{\tabcolsep}{2.5pt}
\begin{tabular*}{\columnwidth}{@{\extracolsep{\fill}}lrcrrrr@{}}
\toprule
Dataset & Open & Jobs $\times$ machines & $L\uparrow$ & $U\downarrow$ & Closed & Mean $g_i$\\
\midrule
\textbf{JSP} & \textbf{91} & & \textbf{14} & \textbf{40} & \textbf{0} & 9.88\%\\
\quad Taillard (Ta30--50) & 12 & 20--30 $\times$ 15--20 & 0 & 1 & 0 &\\
\quad Taillard & 10 & 100 $\times$ 100 & 4 & 10 & 0 &\\
\quad Taillard & 10 & 100 $\times$ 1000 & 0 & 5 & 0 &\\
\quad Taillard & 10 & 1000 $\times$ 1000 & 10 & 10 & 0 &\\
\quad Demirkol (DMU) & 45 & 20--50 $\times$ 15--20 & 0 & 13 & 0 &\\
\quad SWV & 3 & 20 $\times$ 15 & 0 & 0 & 0 &\\
\quad DCT & 1 & 21{,}280 $\times$ 1000 & 0 & 1 & 0$^{\dagger}$ &\\
\addlinespace
\textbf{FJSP} & \textbf{59} & & \textbf{11} & \textbf{30} & \textbf{10} & 32.81\%\\
\quad Behnke & 32 & 20--100 $\times$ 20--60 & 4 & 21 & 9 &\\
\quad Hurink (la, abz) & 15 & 15--20 $\times$ 10--15 & 5 & 3 & 1 &\\
\quad DPP & 10 & 10--20 $\times$ 5--10 & 2 & 5 & 0 &\\
\quad Brandimarte (Mk) & 2 & 20--30 $\times$ 10--15 & 0 & 1 & 0 &\\
\midrule
\textbf{Total} & \textbf{150} & & \textbf{25} & \textbf{70} & \textbf{10} & 18.90\%\\
\midrule
\textbf{FJSP-SDST} & & & & & &\\
\quad SDST-HUdata & 9 & 15--20 $\times$ 5 & 9 & 7 & 9 & 100\%\\
\bottomrule
\end{tabular*}
\par\smallskip\raggedright\scriptsize Section~\ref{sec:metrics} defines $L\uparrow$, $U\downarrow$, and $g_i$. The means include unchanged instances, and the total excludes the FJSP-SDST. $^{\dagger}$Optimum known by construction (Section~\ref{sec:large}).
\end{table}

For the FJSP-SDST, we used the SDST-HUdata benchmark, which adds sequence-dependent setup times to the Hurink instances la01--la20~\cite{ns4s,gonzalez}. On every machine, the setup from job $i$ to job $j$ is $10((j-i)\bmod5)$, so the jobs form five cyclic families with setups from 0 to 40, and alternative machines of an operation have equal processing times. The reference bounds are the best published values, under which eleven of the 20 instances were closed and nine were open (last row of Table~\ref{tab:bench}). For these nine, the upper bounds came from NS4S~\cite{ns4s} and, for la12, from a thesis that evaluated CP solvers~\cite{boonstoppel}. The lower bounds came from that thesis or from the optimum of the same instance without setups, since dropping nonnegative setups relaxes the problem. Both sources predate the snapshot.

\subsection{Computing Resources and Tools}
All agents were Codex~\cite{codex} agents running Astra 6, and Appendix~\ref{app:instructions} reproduces their core instructions. Each of the four agents of the main study ran for 168 hours in total on 32 CPU cores. For the FJSP-SDST, we used two further agents, which ran for about 14 hours (UB) and 23 hours (LB) on 32 physical cores each, with at most eight cores per instance. The agents could call existing solvers as components, including OR-Tools CP-SAT~\cite{cpsat} and OptalCP~\cite{optalcp}, and could produce VIPR certificates for mixed-integer infeasibility~\cite{vipr}. Such offline budgets suit benchmarking and algorithm development rather than real-time dispatching.

The schedules and lower-bound certificates are available at \url{https://github.com/xkuan/scheduling_result}.

\subsection{Verification and Metrics}\label{sec:metrics}
Every schedule reported below passed the independent checker of Section~\ref{sec:problem}, and every lower bound counted in Table~\ref{tab:bench} was verified for the complete instance by the automated global-proof check. For the FJSP-SDST, we accepted a lower bound only with a certificate for the complete instance. The lower-bound agent wrote a certificate checker separate from its search code; we reviewed the source, rebuilt the checker outside the agent's workspace, and ran it on the raw instance files. It rejected four invalid refutations of a feasible assignment for each instance and five further corrupted certificates.

We report the number of strictly better schedules ($U\downarrow$), strictly stronger lower bounds ($L\uparrow$), and closures ($L=U$). For an instance $i$ with initial bounds $[L_0,U_0]$ and our verified bounds $[L_i,U_i]$, the fraction of the initial gap removed is $g_i=1-(U_i-L_i)/(U_0-L_0)$, where the snapshot value is used if we have no new bound. For public upper bounds, we also report the reduction as a fraction of the prior gap, $(U_{\mathrm{prior}}-U_{\mathrm{ours}})/(U_{\mathrm{prior}}-L)$.

An instance counts as closed when a SchedAgent program produced a feasible schedule and the available evidence established a matching global lower bound. The final schedule must be produced by our own program, even when the run used a public incumbent, whereas the lower bound may come from prior work or from a public update after the snapshot. Each instance counts once.

\section{Main Results}\label{sec:results}
This section reports what SchedAgent obtained: first the overall change from the snapshot, then the FJSP closures, the JSP instances, and the FJSP-SDST instances. Section~\ref{sec:cases} explains how the agents arrived at these results.

\subsection{Overall Change From the Snapshot}
Relative to the frozen snapshot, SchedAgent produced 70 strictly better schedules and 25 strictly stronger lower bounds and closed ten FJSP instances. Table~\ref{tab:bench} counts these changes by dataset, and Appendix~\ref{sec:allbounds} lists the bounds of every improved instance. The counts include all verified results of SchedAgent, some of them from agent runs outside the four 168-hour allocations of Section~\ref{sec:setup}, with at most one result per instance and bound direction. Across both problem classes, 74 distinct instances improved, 21 of them on both bounds, with a median gap reduction of 28.64\% among the improved instances. The mean gap reduction is larger for the FJSP than for the JSP because the initial FJSP gaps are small, so removing a single unit is a large fraction of the gap.

Progress on the two bounds was uneven. Better schedules appeared in every dataset except SWV, whereas the stronger lower bounds concentrate on the large Taillard instances (14 of 25) and on FJSP instances (eleven, including five on Hurink Rdata and four on Behnke instances). On the improved instances, the stronger lower bounds alone removed on average 5.8\% ($1000\times1000$) to 30.9\% (Hurink) of the initial gap.

\subsection{Ten FJSP Closures}\label{sec:closures}
\begin{table}[t]
\caption{Instances Closed by SchedAgent}
\label{tab:cases}
\centering\footnotesize
\setlength{\tabcolsep}{3pt}
\begin{tabular*}{\columnwidth}{@{\extracolsep{\fill}}lcrlcr@{}}
\toprule
\multicolumn{3}{@{}c}{FJSP} & \multicolumn{3}{c@{}}{FJSP-SDST (HUdata)}\\
\cmidrule(r){1-3}\cmidrule(l){4-6}
Instance & $[L_0,U_0]$ & $C^*$ & Instance & $[L_0,U_0]$ & $C^*$\\
\midrule
Vdata abz8 & [506,\,507] & 506 & la06 & [864,\,945] & 943\\
Behnke13 & [223,\,229] & 224 & la07 & [762,\,902] & 893\\
Behnke34 & [219,\,223] & 219 & la08 & [845,\,940] & 937\\
Behnke36 & [381,\,388] & 382 & la09 & [878,\,984] & 984\\
Behnke37 & [387,\,391] & 387 & la11 & [1104,\,1232] & 1216\\
Behnke39 & [384,\,389] & 384 & la12 & [960,\,1062] & 1062\\
Behnke53 & [211,\,215] & 212 & la13 & [1065,\,1172] & 1163\\
Behnke55 & [221,\,223] & 221 & la14 & [1125,\,1234] & 1217\\
Behnke56 & [384,\,390] & 384 & la15 & [1153,\,1258] & 1229\\
Behnke58 & [392,\,397] & 392 &  &  & \\
\bottomrule
\end{tabular*}
\par\smallskip\raggedright\scriptsize $[L_0,U_0]$ is the snapshot interval (FJSP) or the best published interval (FJSP-SDST).
\end{table}

Table~\ref{tab:cases} (left) lists all ten closures. Nine come from the work-center instances of Behnke and Geiger~\cite{behnke}, released in 2012. The remaining case, Hurink Vdata abz8, belongs to an FJSP benchmark family introduced in 1994~\cite{hurink}. Its lower bound of 506 has been public since March 2013 and its upper bound of 507 since February 2014, and the extended results of Kobrosly \emph{et al.}~\cite{lion} still list 507. Our schedule of 506, produced in October 2026, reaches the workload bound.

The ten schedules reduced makespans by one to six units. On seven instances, the original lower bound already equaled the optimum, so the new schedule alone closed the gap. On the other three, Behnke13, Behnke36, and Behnke53, the schedule finished one unit above the original bound, and the gap closed through lower bounds raised publicly after the snapshot. For Behnke13 and Behnke36, complete OR-Tools CP-SAT 9.15 models corroborated these bounds by returning infeasible at 223 and 381. These three instances were also reported closed or tightened by others online, but none of our schedules for them coincides with a publicly posted one. One closure came from the lower-bound agent: on Behnke34, it built a full CP-SAT model to test whether a schedule could finish by 219, and the solver found one.

\subsection{JSP Instances up to One Million Operations}\label{sec:large}
The 40 better JSP schedules fall into three groups: 14 on the smaller Taillard and Demirkol instances, 25 on Taillard instances with $10^4$ to $10^6$ operations, and one on DCT.

The online record Optimizizer~\cite{opt} also tracks the first group. It lists 79 open Taillard, Demirkol, SWV, ABZ, and YN instances, more than the 60 in Table~\ref{tab:bench}, because it contains only its own records. We improved 13 of its upper bounds, one on a Taillard and twelve on Demirkol instances, all of which remain open; Appendix~\ref{sec:allbounds} lists the previous and new values with their credits. The makespan fell by a median of six units and by at most 24, on DMU75. As a fraction of the prior gap to the lower bounds on Optimizizer, the median reduction was 5.22\% and the mean 7.30\%. The 14th schedule, for DMU61, improves on the snapshot but only matches a record held by others.

Industrial planning problems often involve thousands of jobs and machines, and on such industrial-size instances~\cite{dacol} both directions advanced. The 30 open Taillard instances with $10^4$ to $10^6$ operations account for 25 better schedules and all 14 stronger JSP lower bounds. All ten $100\times100$ and five $100\times1000$ instances received better schedules, and four $100\times100$ instances received stronger lower bounds. On each of the ten $1000\times1000$ instances, both bounds improved: the schedules became 13{,}987 to 19{,}513 units shorter and the lower bounds rose by 11{,}596 to 19{,}026 units, together removing 10.3\% to 13.0\% of each gap.

On the reentrant DCT instance, in which 144 jobs revisit a machine, a guarded repair of machine blocks produced a schedule of 600{,}000, down from 600{,}019. Every machine carries exactly 600{,}000 units of work, so this schedule has no idle time. Da Col and Teppan generated the instance from such a schedule~\cite{dctgen}, so its optimum was known by construction, and we do not count it as a closure. According to JSPLib~\cite{jsplib}, they also reported solving it with CP Optimizer in six hours, but JSPLib could not reproduce this result and still lists 600{,}019. We therefore count our schedule as an improvement.

\subsection{Extension to the FJSP-SDST}\label{sec:sdst}
To test whether the workflow carries over to an industrial constraint, we applied it to the nine open SDST-HUdata instances (Section~\ref{sec:setup}). All nine instances closed (Table~\ref{tab:cases}, right): for each, a verified schedule has makespan $C^*$, and a checked certificate excludes every machine assignment at horizon $C^*-1$. Together with the eleven earlier closures, every instance of SDST-HUdata now has a proven optimum. The lower bounds rose by 888 units in total. Relative to the public upper bounds, seven schedules were shorter, by 85 units in total, and two matched; for la12, we also obtained the first verifiable schedule of 1062, a value previously reported without a schedule~\cite{boonstoppel}. Table~\ref{tab:sdst} lists the published values by method. The certificates cover 65,536 machine assignments with 63.4 million search-tree nodes. Replaying them took 1,927 CPU seconds in total and at most 376 wall-clock seconds per instance.

\begin{table}[t]
\caption{Upper Bounds by Method on SDST-HUdata}
\label{tab:sdst}
\centering\footnotesize
\setlength{\tabcolsep}{3pt}
\begin{tabular*}{\columnwidth}{@{\extracolsep{\fill}}lrrrrr@{}}
\toprule
Instance & NS4S~\cite{ns4s} & CPO~\cite{boonstoppel} & OR-Tools~\cite{boonstoppel} & SchedAgent & Time (s)\\
\midrule
la06 & 945 & 952 & 963 & \textbf{943} & 1.21\\
la07 & 902 & 914 & 930 & \textbf{893} & 24.98\\
la08 & 940 & 947 & 940 & \textbf{937} & 0.81\\
la09 & \textbf{984} & 988 & 997 & \textbf{984} & 0.29\\
la11 & 1232 & 1243 & 1271 & \textbf{1216} & 182.48\\
la12 & 1070 & \textbf{1062} & 1162 & \textbf{1062} & 3.08\\
la13 & 1172 & 1181 & 1220 & \textbf{1163} & 92.11\\
la14 & 1234 & 1235 & 1254 & \textbf{1217} & 3.43\\
la15 & 1258 & 1259 & 1351 & \textbf{1229} & 92.19\\
\bottomrule
\end{tabular*}
\par\smallskip\raggedright\scriptsize Bold marks the optimum $C^*$. NS4S ran for under 20 seconds, and CP Optimizer (CPO) and OR-Tools for 900 seconds on eight threads, on machines different from ours. Time is SchedAgent's median first hit of $C^*$ over three seeds on eight cores.
\end{table}

To check repeatability, we ran one cold-start search program of the upper-bound agent on all nine instances with seeds 0, 17, and 91. Each run had 900 seconds on eight physical cores and received no schedule or known optimum. The program reached the certified optimum in all 27 runs (Table~\ref{tab:sdst}, last column). The median time to first reach the optimum was 3.99 seconds, 26 runs reached it within 300 seconds, and the slowest took 655 seconds on la11. These are the first-hit times in the run logs, and the certificates were produced and checked separately. The program was developed on these instances, so these runs show repeatability on one benchmark family rather than performance on unseen instances.

\section{From Outcomes to Algorithms}\label{sec:cases}
Section~\ref{sec:scope} stated that the type of an outcome determines what the next experiment can build on. This section shows how that worked in practice. Each case starts from an outcome, names its type, and follows the change to the program and its effect; Table~\ref{tab:chain} gives an overview. The cases illustrate the mechanism and were not sampled at random. Appendices~\ref{app:abz8}--\ref{app:algdev} and~\ref{app:sdst} give further details.

\begin{table}[t]
\caption{From the Outcome of a Run to the Next Step}
\label{tab:chain}
\centering\footnotesize
\begin{tabular*}{\columnwidth}{@{}p{.19\columnwidth}@{\extracolsep{\fill}}>{\raggedright\arraybackslash}p{.365\columnwidth}>{\raggedright\arraybackslash}p{.37\columnwidth}@{}}
\toprule
Case & Outcome & Next step and effect\\
\midrule
\multicolumn{3}{@{}l}{\emph{Scoped exclusion}}\\
Vdata abz8 & Fixed routing fails at 506 & Use it as a guide; 506 found\\
Behnke37 & Entry choices fail at 387 & Propose others; 387 found\\
DPP05a & Nearby routings fail at 2196 & Cover incomplete; no bound\\
\addlinespace
\multicolumn{3}{@{}l}{\emph{Schedule found, no improvement}}\\
DMU75 & 6196 with incumbent 6186 & Restart from it; 6177 found\\
\addlinespace
\multicolumn{3}{@{}l}{\emph{Timeout}}\\
Rdata abz7 & Check of the proof at 504 & Split into 64 parts; $L=505$\\
\addlinespace
\multicolumn{3}{@{}l}{\emph{Full exclusion}}\\
$1000\times1000$ & Job costs exceed capacity & Refine prices; $L$ rises again\\
FJSP-SDST & All assignments fail & $L=C^*$ on all nine\\
\bottomrule
\end{tabular*}
\end{table}

\subsection{A Failed Assignment Becomes a Guide}\label{sec:abz8}
On Vdata abz8, the FJSP upper-bound agent first tried to keep every machine load at or below 506 (routing A in Fig.~\ref{fig:arch}(d)). The resulting schedule still took 507: one machine had 487 units of work and could start no earlier than time 20. A second routing (routing B), differing in 80 assignments, removed this obstruction, but its best possible sequence still took 507. This is the scoped exclusion that opened Section~\ref{sec:scope}: with $\Phi$ fixing the routing, (\ref{eq:scope}) requires the next search to reopen machine assignments. It does not say which ones, and routing B had come within one unit of the target.

The agent therefore turned the assignments of routing B from constraints into preferences, in a beam search that chose machines and start times jointly. Since the 300 operations require 7586 units of work under every routing, (\ref{eq:slack}) gave the search a shared idle budget of $15\times506-7586=4$. At 505 the same expression is $-11$, which confirms the known lower bound of 506. The search always extends the open machine with the earliest end. It discards a partial schedule that exceeds the idle budget or in which some job can no longer finish by 506, and applies further capacity and timing tests when at most 35 operations remain. States are ranked by projected job completion times, a random term, and a penalty $\lambda\bar D$, where $\bar D$ measures deviation from the schedule of routing B.

\begin{table}[t]
\caption{Vdata abz8 Searches With and Without the Guide}
\label{tab:guide}
\centering\footnotesize
\begin{tabular*}{\columnwidth}{@{\extracolsep{\fill}}lrr@{}}
\toprule
 & Guided & Unguided ($\lambda=0$)\\
\midrule
Expanded states & 51,240,753 & 51,237,408\\
States reaching the final tests & 470,109 & 481,727\\
States kept after the final tests & 9,594 & 6,253\\
Maximum depth (of 315 decisions) & 315 & 270\\
Makespan found & 506 & none\\
Time (s) & 127.76 & 134.45\\
\bottomrule
\end{tabular*}
\par\smallskip\raggedright\scriptsize One run each with the same random draws, seed, width, and 24-pass budget. The final tests are the capacity and timing tests applied when at most 35 operations remain.
\end{table}

The search reached 506 on pass 24 after 127.76 seconds, and an archived replay returned the identical schedule. It differed from the guide in 177 machine assignments. Fourteen machines ran continuously, leaving all four idle units on machine 10. To isolate the effect of the guide, we set $\lambda=0$ while preserving the random draws, seed, width, and 24-pass budget. This run produced no schedule (Table~\ref{tab:guide}). The guide thus changed where the search went, not how much it searched: the two runs expanded almost the same number of states, but a larger share of the guided states survived the final capacity and timing tests (2.04\% against 1.30\%), and only the guided run reached the full depth of 315 decisions. In this pair of runs, the failed routing was useful as a preference even though it had failed as a constraint. Because the seed and pass limit came from a successful run, the comparison describes one trajectory and does not estimate average performance.

\subsection{Choosing Which Decisions to Reopen}\label{sec:behnke}
An exclusion says that some decision must change, and the structure of the instance can show which one. Five of the Behnke instances in Table~\ref{tab:cases} involved jobs that pass through an entry center, three intermediate operations, and an exit center, a structure typical of multistage production lines. The agent exploited a constraint that runs backward through the job (Fig.~\ref{fig:loop}(c)). If job $j$ starts its exit operation at $b_j$, its first operation must finish by a deadline $d_j$, which equals $b_j$ minus the shortest durations of the three intermediate operations. For a fixed entry assignment, sorting the jobs by increasing deadline tests whether a machine can meet all of its deadlines. A failed test excludes only this entry assignment under the given exits.

On Behnke37, all four exit machines were necessary at 387, with 94{,}109{,}400 ordered choices for their first jobs. Successive tests left five partial exit schedules, which the agent reused to generate entry deadlines. Of 1434 deadline tests, 1431 failed, two remained unresolved, and one led to a complete schedule of length 387. The same reasoning identified different decisions to reopen on other instances. On Behnke39, the program fixed eight jobs in boundary roles and searched for a compatible middle; on Behnke13, it had to revise both ends along with the middle. Each final Behnke run started from the incumbent of an earlier run and took 95 to 360 seconds of one core, excluding earlier development and search.

\subsection{Schedules That Do Not Improve}\label{sec:dmu}
A run can also succeed in finding a schedule and still leave the bound unchanged. The JSP upper-bound agent kept such schedules as starting points. Its controller alternated 30-second phases of a tabu search that changed critical machine orders with OptalCP phases of up to 600 seconds on the complete instance, and it held a pool of schedules separate from the verified incumbent, so a worse schedule could supply the starting order of a later CP phase.

On DMU75, the third CP phase returned 6220 and the fourth returned 6196, while the incumbent was 6186. The controller passed the schedule of 6196 through the next tabu phase to the fifth CP phase, which reached 6177 about 2859 seconds into the run. From the same input and seed, a tabu-only control of approximately 3500 seconds retained 6186. This paired run tested the controller as a whole; the control changes both the search engine and the information passed between phases. Later runs reached our final value of 6162.

What a restart may change also depended on the size of the instance. Up to $10^5$ operations, upper-bound programs supplied the start times of the incumbent as hints to a complete OptalCP model~\cite{optalcp} and ran large neighborhood search. At $10^6$ operations, they worked on time windows instead of a complete model, so that $\Phi$ fixed all operations outside the window. Each single-core search of a few minutes computed forward and backward longest paths in the disjunctive graph of the best verified schedule and selected windows around near-critical machine arcs. Within a window, it released up to 36 connected machines, reinserted operations or short blocks, and refined the result by tabu search. A move was accepted only if the whole graph remained acyclic and the makespan decreased, and each accepted schedule was replayed over all $10^6$ operations from the original files. In a late stage, after most of the reduction had been achieved, the ten instances received 905 such searches using 95.6 core-hours. They were spread over five scheduler submissions, and every submission improved all ten instances. In total, 589 of the searches shortened the schedule.

\subsection{From Timeouts and Partial Covers to Valid Bounds}\label{sec:pricing}
In the lower-bound direction, the question is whether the evidence covers every schedule. On Hurink Rdata abz7, the FJSP lower-bound program proposed raising the bound from 504 to 505. The first independent check timed out, which proved nothing, so the bound stayed pending and the agent divided the verification into 64 parts. The completed check established that the first and last 252 time units require at least 133 and 62 units of idle time, respectively, one more in total than the 194 available under (\ref{eq:slack}). Only then did the bound rise.

On DPP05a, the cover remained incomplete. The search started from a schedule of length 2197 and excluded, at horizon 2196, every routing that changes the machines of at most ten operations. More distant routings remained unresolved. An attempt at the easier horizon 2195 ended in the same way: of 1,031 branches of the search, 475 were excluded and 556 remained undecided. In both cases the exclusions did not meet the coverage condition of (\ref{eq:cover}), and the global lower bound did not rise. Such a result can direct the next search, but the certification layer cannot report it as a bound.

A relaxation of the complete instance avoids the question of coverage, because it holds for every schedule. For the million-operation JSPs, the agent assigned a nonnegative price $q_{mt}$ to each machine-time slot at horizon $H$. If $c_j$ bounds from below the price of placing job $j$ while respecting its operation order, every feasible schedule must satisfy
\begin{equation}
 \sum_j c_j\le\sum_m\sum_{t=0}^{H-1}q_{mt},\label{eq:price}
\end{equation}
since each occupied slot can be charged only once. The agent could therefore search for prices that violate (\ref{eq:price}) and let a checker recompute the job costs separately, by dynamic programming over bins of possible operation delays. For \inst{tai\_1000\_1000\_1}, the checked sum exceeds capacity at $H=563{,}691$, which proves the bound of 563,692 without constructing joint machine orders. In an earlier series of certificates, refining the price intervals and delay bins contributed 5,072 to 5,472 units to the bound of each instance, and the independent check took 5 to 34 seconds, at most 1.2\% of the search that found the prices.

\subsection{Covering Every Assignment With Setups}\label{sec:labels}
For the FJSP-SDST, scoped exclusions were composed into a complete cover. Both agents used the same representation of the cyclic setups in SDST-HUdata. Along the sequence of a machine, each operation receives a label $k$: the first operation receives the family of its job, $j\bmod5$, and each transition from $a$ to $b$ adds $s_{ab}/10$. The labels never decrease, and the total setup time incurred between two operations of the sequence equals ten times the difference of their labels. Machine $m$ with assigned workload $W_m$ can therefore finish by $H$ only if
\begin{equation}
 k_{\mathrm{last}}-k_{\mathrm{first}}\le\left\lfloor (H-W_m)/10\right\rfloor.\label{eq:labels}
\end{equation}
Like (\ref{eq:slack}), this inequality charges setups and idle time to one budget, now on each machine, and it serves both directions.

The upper-bound agent used (\ref{eq:labels}) to screen machine assignments and searched over labels instead of permutations. The lower-bound agent enumerated every machine assignment, 2,048 to 16,384 per instance, so that each exclusion had one assignment as its scope. A single-machine test excluded some assignments at once. For the others, the program propagated intervals of labels and start times across machines and branched on label residues and integer start times. The certificate records each split and each contradicted leaf, and the checker verifies every leaf from the raw instance. Excluding $H=C^*-1$ for every assignment satisfies (\ref{eq:cover}) and proves the bound $C^*$. The single-machine test alone raised the nine lower bounds by 387 units in total; propagation and branching added the other 501.

\section{Discussion and Conclusion}\label{sec:discussion}
\subsection{Comparison With Related Work}
We compare with peer-reviewed studies that explicitly count improved bounds, each under its own benchmark and reference values; Appendix~\ref{sec:history} tabulates them. Li \emph{et al.}~\cite{htsfp} reported 13 new upper bounds across 185 classical job shops. SchedAgent lowered two of them further, from 1960 to 1958 on Ta49 and from 3699 to 3696 on DMU20. On the proof side, Yuraszeck \emph{et al.}~\cite{cpbounds} reported seven new lower bounds and one proof of optimality on 80 open classical instances, and Heinz \emph{et al.}~\cite{heinz} improved the lower bounds of 78 out of 84 open classical instances with 900 seconds per instance. On the nine SDST-HUdata instances, the certified optima are shorter than the best values of NS4S~\cite{ns4s} on eight instances and equal on la09. NS4S reported runs of under 20 seconds, so the difference reflects computing budgets as well as methods.

JSPLib~\cite{jsplib}, maintained by the vendor of OptalCP, shows how hard these instances are. It credits OptalCP with proofs that took up to 40 hours, yet 91 of its 376 JSP instances were still open in our snapshot. For the open DCT instance, it lists a 24-hour OptalCP run that ended at 600{,}019, whereas our schedule has length 600{,}000.

\subsection{Implications and Limitations}
Three lessons transfer to industrial practice. First, separating discovery from certification lets an organization use LLM agents without trusting them: every schedule is checked against the shop constraints, and every optimality claim is checked for scope. When setup times were added, the instructions and checkers changed, but the workflow did not. Second, the outputs of SchedAgent are conventional programs, schedules, and certificates. They can be inspected, rerun, and integrated into advanced planning and scheduling systems without an LLM in the loop, or used offline to benchmark a deployed dispatcher, including learned policies~\cite{song2023,yuan2026}. Third, the scope-aware evidence model of Section~\ref{sec:scope} applies to recurring production instances: a proof that a fixed assignment cannot meet a due date tells a planner to reroute work, whereas a solver timeout does not.

The agents selected their own targets, so the improvement counts do not estimate success rates on randomly drawn instances. The matched comparisons on Vdata abz8 and DMU75 describe single trajectories rather than averages over seeds; only the FJSP-SDST runs were repeated with three seeds, on the instances used to develop the program. All benchmark instances are static and deterministic, and the SDST-HUdata setups are cyclic and identical on all machines; real shops have arbitrary setups, dynamic arrivals, and machine breakdowns. The certificate checker for the FJSP-SDST was written by an agent; we reviewed the source and tested it on invalid certificates, but it shares the proof format with the search. Finally, we did not compare with human experts given the same code, schedules, and CPU budget.

\subsection{Conclusion}
This article presented SchedAgent, a workflow in which LLM agents develop scheduling algorithms and every run is recorded with the scope in which its outcome holds. The scope tells the agents which decisions the next experiment must reopen, and it tells an independent certification layer whether a bound may change. Starting from 150 open instances, SchedAgent produced 70 strictly better schedules and 25 strictly stronger lower bounds, closed ten FJSP instances, and improved both bounds on all ten million-operation instances. It also closed the nine open SDST-HUdata instances, so every instance of that benchmark now has a proven optimum.

Many manufacturing plants face scheduling problems that have never been posed as benchmarks and still rely on dispatching rules or rarely revisited solver settings. Future work will apply the workflow to such problems, including dynamic and multiobjective scheduling, and study how certified bounds can support the validation of deployed scheduling software.

\bibliographystyle{IEEEtran}
\bibliography{reference}

\clearpage
\onecolumn
\useRomanappendicesfalse
\appendices
\section{How the Vdata abz8 Schedule Changed}\label{app:abz8}
\begin{figure}[!ht]
\centering
\includegraphics[width=.83\textwidth]{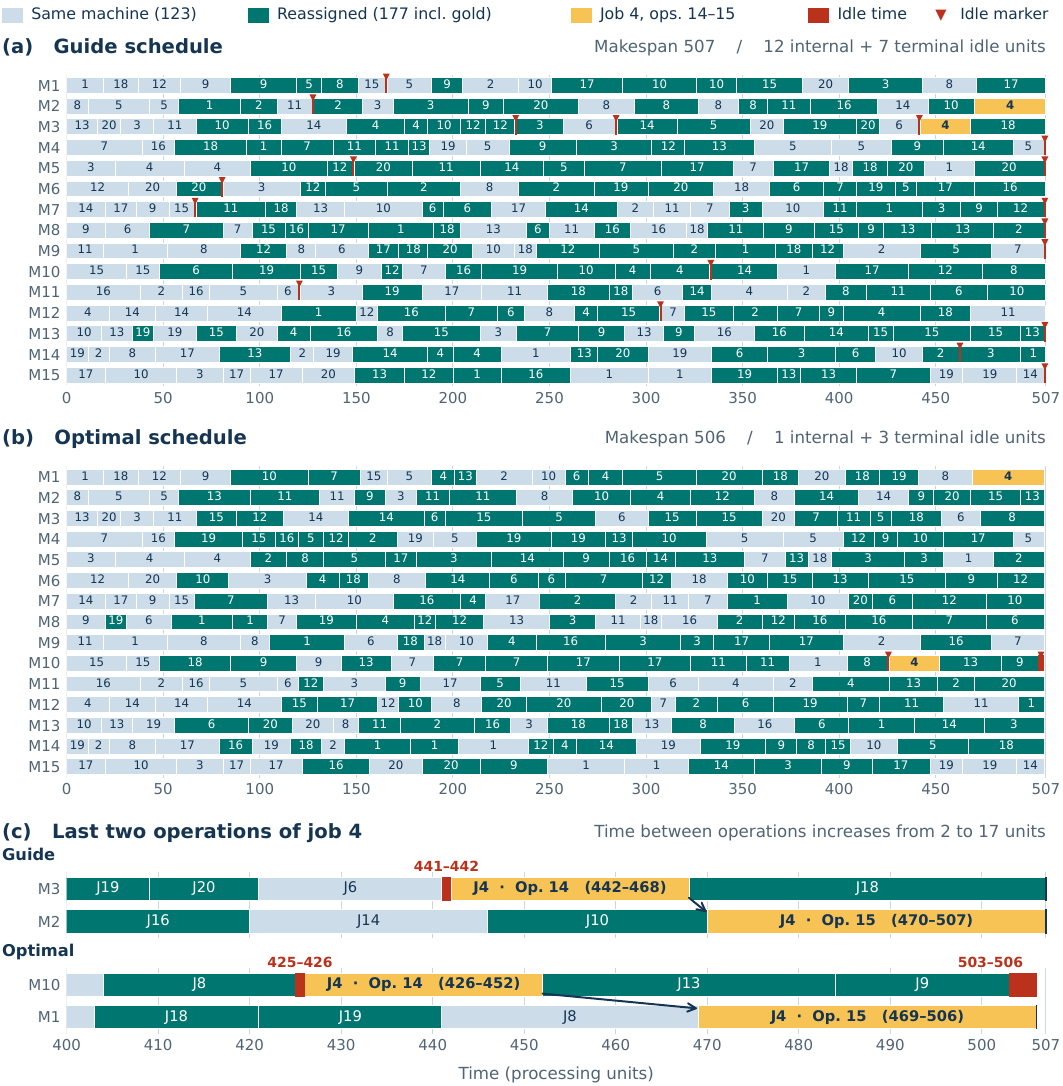}
\caption{Vdata abz8 schedules. Each bar represents an operation labeled by job number. (a) The 507 schedule of routing B, used as the guide. (b) The optimal schedule of length 506 found by the guided beam search. Colors indicate whether an operation changed machines between (a) and (b). (c) The last two operations of job 4; arrows connect the operations highlighted in gold. Red triangles mark idle intervals.}
\label{fig:gantt}
\end{figure}

Figure~\ref{fig:gantt} compares the 507 schedule of routing B, used as the guide, with the optimal schedule found by the beam search. Both require 7586 units of work. Reducing the horizon by one unit across 15 machines cuts total idle time from 19 units to four.

\noindent\textit{Following job 4.}
Operation 13 finishes 16 units earlier, so operation 14 can start at 426 on M10 instead of 442 on M3. In the guide, job 4 waits two units for job 10 to release M2 at 470. In the optimum, it waits 17 units for job 8 to release M1 at 469. The extra 15 units of waiting absorb all but one unit of the earlier finish.

\noindent\textit{Accounting for idle time.}
In (b), 14 machines run continuously. M10 waits for job 4 during $[425,426)$ and finishes at 503. The unused interval $[503,506)$ accounts for the remaining three units.
\clearpage
\setlength{\columnsep}{1pc}\setlength{\multicolsep}{6pt}
\begin{multicols}{2}
\section{Search Details and Paired Comparison}
Table~\ref{tab:starts} records the last improvement on six instances. For example, Behnke13 had already improved from 226 to 225 before the run reaching 224.

\begin{table}[H]
\caption{Warm-start search on six FJSP instances}
\label{tab:starts}
\centering\footnotesize
\begin{tabular*}{\columnwidth}{@{\extracolsep{\fill}}lrrrr@{}}
\toprule
Instance & Jobs $\times$ machines & Start & Final & Seconds \\
\midrule
Vdata abz8 & $20\times15$ &507&506&127.76\\
Behnke13 & $50\times20$ &225&224&321.16\\
Behnke36 & $100\times40$ &383&382&172.86\\
Behnke37 & $100\times40$ &388&387&95.30\\
Behnke39 & $100\times40$ &385&384&359.97\\
Behnke58 & $100\times60$ &393&392&228.28\\
\bottomrule
\end{tabular*}
\par\smallskip\raggedright\scriptsize Start is the incumbent of the producing run. Final is the verified makespan. Times measure time to the Vdata result or one-core allocation for each Behnke run. They exclude earlier development and search.

\end{table}

\subsection{Necessary Conditions for Vdata abz8}
At $H=506$, the idle budget is $15\cdot506-7586=4$. Every machine must finish at or after 502. Its last operation must end a job since any successor takes at least 11 units. Thus at least 15 of the 20 jobs must finish in $[502,506]$.

\subsection{Constructing a Schedule under the Idle Budget}
Algorithm~\ref{alg:beam} summarizes the search. At $H=506$, it begins with empty machine sequences and uses an earlier schedule of length 507 as a guide. A state records the next operation and ready time $r_j$ of each job, the end $e_m$ of each machine prefix, the set of closed machines, and the accumulated idle time $s$. The solver selects the open machine with the earliest end. For each job whose next operation $o$ can run there, it proposes
\begin{equation}
 t=\max\{e_m,r_j\},\quad s'=s+t-e_m,\quad
 e'_m=r'_j=t+p_{om}.\label{eq:trans}
\end{equation}
The child must satisfy $s'\le 4$ and $e'_m\le506$. A separate action closes the machine and charges $506-e_m$ units. Thus a full path contains 300 operation decisions and 15 closures.

For each unfinished job $j$, let $P_j$ be its remaining processing time. All open machine prefixes end at or after $f=\min_m e_m$, where closed machines have end time $H$. Under prefix extension, the job cannot finish before $B_j=\max(r_j,f)+P_j$. The solver rejects a state if any $B_j>H$. For a finished job we take $B_j=r_j$. This test can reject a state even when each job would fit if a machine were immediately available.

When at most 35 operations remain, the search tests whether sets of operations can fill the remaining machine capacities. A set assigned to machine $m$ must fit in $H-e_m$. Even if all remaining idle time were spent on that machine, it would still need at least $\max(0,H-e_m-(4-s))$ units of work. The solver considers eligible sets within these limits and checks whether they can cover each remaining operation exactly once. A second test uses timing information to eliminate incompatible choices. Reaching a computational limit leaves a test unresolved. The beam can still retain that state.

\begin{algorithm}[H]
\caption{Guided idle-budget beam search}
\label{alg:beam}
\small
\begin{algorithmic}[1]
\Require instance, horizon $H$, guide schedule $\sigma_g$, width $w$, passes $P$
\State $S\gets MH-W$; $\mathcal{B}\gets\{$empty state$\}$
\For{pass $=1,\dots,P$}
  \State sample $(\lambda,\eta)$; $\mathcal{B}\gets\{$empty state$\}$
  \For{layer $=1,\dots,|O|+M$}
    \State expand each state on its earliest open machine by (\ref{eq:trans}) or close it
    \State discard children with $s'>S$, $e'_m>H$, or $\max_j B_j>H$
    \State apply cover and timing tests when $\le35$ operations remain
    \State score children by (\ref{eq:score}) against $\sigma_g$; keep $w$ best, reserving places per idle level
  \EndFor
  \If{a complete state exists} \Return its schedule \EndIf
\EndFor
\State \Return no schedule found
\end{algorithmic}
\end{algorithm}

\subsection{Using the Guide without Fixing Assignments}
The guide in Fig.~\ref{fig:gantt}(a) is the schedule of routing B, whose optimum with fixed assignments is 507. The search can therefore use its assignments as preferences only. For each dispatched operation the guide penalty is one for changing its machine, plus $0.05$ times the absolute start-time shift divided by $H$. Let $\bar D$ be the mean penalty over the dispatched operations and $n$ the number of jobs. The beam prefers smaller values of
\begin{equation}
 R=\frac{\max_j B_j}{H}+\frac{0.10}{nH}\sum_j B_j
       +\lambda\bar D+\eta\,\xi,\label{eq:score}
\end{equation}
where $\xi$ is a uniform draw on $[0,1)$. The first pass uses $(\lambda,\eta)=(0.15,0.015)$. Later passes sample $\lambda$ uniformly from $[0,0.6)$ and $\eta$ from $[0.01,0.11)$. The score permits deviations from the guide even when the guide's assignment remains feasible for the current prefix. Within each layer the beam reserves places for each attained idle level $s\in\{0,1,2,3,4\}$, then fills vacant places in score order. This preserves some states that have already used most of the idle budget but have more favorable job positions.

Earlier runs of widths 2048 and 8192 retained 507. The successful run used one thread, width 8192, and seed 1061. It reached 506 on pass 24. An archived replay with GCC 14.4 returned the identical schedule in 128.39 seconds. The checker reconstructed all 300 starts.

\subsection{What Did Guidance Change?}
Setting $\lambda=0$ while preserving the random draws, seed, width and 24-pass budget gave no schedule in 134.45 seconds. Table~\ref{tab:guidance} compares this run with the successful trajectory.

\begin{table}[H]
\caption{Matched Vdata abz8 searches with and without guidance}
\label{tab:guidance}
\centering\footnotesize
\begin{tabular*}{\columnwidth}{@{\extracolsep{\fill}}lrr@{}}
\toprule
Search statistic & Guided & Unguided\\
\midrule
Expanded states & 51,240,753 & 51,237,408\\
States entering the cover test & 470,109 & 481,727\\
Rejected by the cover test & 384,666 & 373,281\\
Rejected by the timing test & 75,849 & 102,193\\
Passed to ranking & 9,594 & 6,253\\
Maximum depth (out of 315) & 315 & 270\\
Target attained & Yes & No\\
\bottomrule
\end{tabular*}
\par\smallskip\raggedright\scriptsize Each column represents one run of 24 passes. The two rejection counts and the count passed to ranking partition the states entering the cover test. Unresolved states can pass to ranking.
\end{table}

The expansion counts differ by less than $0.01\%$. The guided run sent fewer states to the cover test but retained $2.04\%$ after both filters, compared with $1.30\%$ without guidance. The 9594 and 6253 surviving states share ancestors and cannot be treated as independent trials. The seed and pass limit came from a successful run, precluding an estimate of average performance.

\section{Additional Evidence on Algorithm Development}\label{app:algdev}
\subsection{Testing Entry Deadlines on Behnke Instances}
Consider a job with one operation at an entry center, three intermediate operations, and one at an exit center. If job $j$ starts its exit operation at $b_j$, its first operation must finish by
\begin{equation}
 d_j=b_j-\sum_{k=2}^{4}\min_{m\in M_{jk}}p_{jk,m},
\end{equation}
where $M_{jk}$ lists the eligible machines for operation $k$ and $p_{jk,m}$ gives its duration on machine $m$. For a fixed entry assignment, sorting the jobs by increasing deadline tests whether that machine can meet all these deadlines. Passing the test leaves the intermediate operations to be scheduled.

At horizon 387 on Behnke37, three exit machines cannot accommodate all the exit work. Choosing the first job for each of the four labeled machines yields $100\cdot99\cdot98\cdot97=94{,}109{,}400$ possibilities. Capacity and timing tests left 350. Checking the first four operations of the selected jobs left seven choices, and testing second jobs at the exit left five.

The producing run used previously generated exit prefixes and evaluated 1434 entry deadline tests. Of these, 1431 failed, two remained unresolved, and one yielded an assignment. Completing the middle for this assignment produced 387. The 1434 tests count proposed entries under the retained exits. They use a different unit of counting from the original exit choices. On Behnke36, the search tested 874 alternatives before it reached 382.

\subsection{Separating Early and Later Gains on DMU Instances}
Table~\ref{tab:dmu} traces four of the improvements in Table~\ref{tab:site}. The four early runs used seed 23. DMU79 used four cores during the CP phases. The other three runs used one core each. Each run began with a locally generated schedule, which could itself descend from a public warm start.

\begin{table}[H]
\caption{Early hybrid searches and final makespans}
\label{tab:dmu}
\centering\footnotesize
\begin{tabular*}{\columnwidth}{@{\extracolsep{\fill}}lrrrr@{}}
\toprule
Instance & Start & Early hybrid & Final & Wall time (s)\\
\midrule
DMU75 & 6186 & 6177 & 6162 & 3496.04\\
DMU77 & 6739 & 6735 & 6723 & 3498.84\\
DMU78 & 6744 & 6739 & 6723 & 3498.84\\
DMU79 & 6899 & 6877 & 6876 & 3498.85\\
\bottomrule
\end{tabular*}
\par\smallskip\raggedright\scriptsize Time covers the early hybrid run. Final is our value in Table~\ref{tab:site}. The two changes sum to the gain in that table.
\end{table}

\subsection{Verifying a Price Certificate}
For a fixed machine order within a job, define the delay of an operation as its start time minus the sum of all preceding processing times in the job. Delays cannot decrease along the chain. The checker partitions possible delays into bins and computes the cheapest placement of each operation within each bin. It then minimizes the sum of these costs over nondecreasing bin sequences by dynamic programming. Every feasible job placement induces one such sequence. The minimum therefore bounds its price from below, even if two individually cheapest placements in the same bin violate their relative order.

On \inst{tai\_1000\_1000\_8}, refining only the delay bins raised the checked bound from 556,129 to 559,201, and refining the price intervals as well raised it to 561,521.

For the coarse and fine certificates of the ten instances, the independent check took 5 to 34 seconds, at most 1.2\% of the search that found the prices, and it evaluates each job separately. Refining the price intervals from 4096 to 1280 time units and the delay bins from 1024 to 128 raised every bound by 5,072 to 5,472 units. The published certificates use intervals of 320 units and prove the bounds in Table~\ref{tab:allbounds}.

\subsection{Excluding Nearby Routings on DPP05a}
The FJSP lower-bound search started from a schedule of length 2197. It assigned 2196 units of work to each of four machines and 2197 to the fifth. The target of 2196 offers only $5\cdot2196=10{,}980$ machine units, one fewer than the assigned workload, so a change of order alone cannot suffice. The agent grouped routings by the number of operations that change machines relative to this schedule. No routing at distance one or two met all five capacity limits. Exactly one did at distance three: two operations moved from machine 4 to machine 5 and one moved back, changing their durations from $(24,36,59)$ to $(21,37,59)$. Only machine 4 had any slack, a single unit, and an exact sequencing test excluded this assignment. Machine time windows and sequencing tests excluded all capacity-feasible assignments at distances nine and ten. Thus any schedule meeting 2196 must reassign at least eleven operations relative to this starting schedule. More distant routings remained unresolved, so the global lower bound did not rise. In the notation of Section~\ref{sec:scope}, the fixed decisions $\Phi$ kept the routing within distance ten of the starting schedule.

\section{Bounds of Every Improved Instance}
\label{sec:allbounds}
Table~\ref{tab:allbounds} lists the snapshot bounds and our bounds for every instance on which we improved at least one of them: 40 JSP, 34 FJSP, and nine FJSP-SDST instances. The reference values for the JSP and FJSP are those of the frozen snapshot of October 17, 2026. For the FJSP-SDST they are the best published values. As in the main text, the table leaves out Mk13, Behnke60, and DMU16, for which values at least as good as ours had been reported publicly before the snapshot date. The counts in the main text follow from this table.

Table~\ref{tab:site} compares our results with the upper bounds on the online record \href{https://optimizizer.com/jobshop.php}{Optimizizer} for the 13 JSP instances discussed in Section~\ref{sec:large}. The previous values can be lower than the snapshot values in Table~\ref{tab:allbounds} because the two records were read at different dates.

\begin{table}[H]
\caption{JSP upper bounds on Optimizizer}
\label{tab:site}
\centering\footnotesize
\begin{tabular*}{\columnwidth}{@{\extracolsep{\fill}}llrrr@{}}
\toprule
Instance & Prior credit & Prior & Ours & Gain\\
\midrule
Ta49 & \href{https://doi.org/10.1080/24725854.2025.2532071}{HTSFP2024} & 1960 & 1958 & 2\\
DMU20 & \href{https://doi.org/10.1080/24725854.2025.2532071}{HTSFP2024} & 3699 & 3696 & 3\\
DMU66 & MS2026 & 5690 & 5685 & 5\\
DMU67 & HUSTLLG2026 & 5774 & 5768 & 6\\
DMU68 & MS2026 & 5735 & 5733 & 2\\
DMU70 & \href{https://doi.org/10.1007/s10489-021-02406-2}{PMAEDC2019} & 5868 & 5855 & 13\\
DMU71 & MS2026 & 6204 & 6201 & 3\\
DMU73 & HUSTLLG2026 & 6132 & 6121 & 11\\
DMU75 & OptalCP2026 & 6186 & 6162 & 24\\
DMU76 & OptalCP2026 & 6708 & 6705 & 3\\
DMU77 & HUSTLLG2026 & 6739 & 6723 & 16\\
DMU78 & HUSTLLG2026 & 6744 & 6723 & 21\\
DMU79 & HUSTLLG2026 & 6899 & 6876 & 23\\
\bottomrule
\end{tabular*}
\par\smallskip\raggedright\scriptsize Prior credit gives the Optimizizer identifier for the previous upper bound; links lead to the publications. Gain is the reduction in makespan (Prior $-$ Ours).
\end{table}

\begin{table*}[!t]
\caption{Snapshot bounds and our bounds for all improved instances}
\label{tab:allbounds}
\centering\footnotesize
\renewcommand{\arraystretch}{.88}\setlength{\tabcolsep}{4pt}
\begin{tabular*}{\textwidth}{@{\extracolsep{\fill}}lrrrr@{\hspace{2em}}lrrrr@{}}
\toprule
 & \multicolumn{2}{c}{Snapshot} & \multicolumn{2}{c}{Ours} & & \multicolumn{2}{c}{Snapshot} & \multicolumn{2}{c}{Ours}\\
\cmidrule(lr){2-3}\cmidrule(lr){4-5}\cmidrule(lr){7-8}\cmidrule(l){9-10}
Instance & LB & UB & LB & UB & Instance & LB & UB & LB & UB\\
\midrule
\multicolumn{10}{@{}l}{\textbf{JSP}}\\
DCT$^{\dagger}$ & 600000 & 600019 & -- & 600000 & Tai 100$\times$100 no.~6 & 61360 & 77258 & 62786 & 75771\\
DMU20 & 3632 & 3699 & -- & 3696 & Tai 100$\times$100 no.~7 & 64040 & 77670 & -- & 76234\\
DMU61 & 5038 & 5166 & -- & 5159 & Tai 100$\times$100 no.~8 & 63224 & 76956 & -- & 76316\\
DMU66 & 5526 & 5692 & -- & 5685 & Tai 100$\times$100 no.~9 & 62631 & 78219 & 63753 & 76755\\
DMU67 & 5661 & 5774 & -- & 5768 & Tai 100$\times$100 no.~10 & 64866 & 76869 & -- & 75391\\
DMU68 & 5513 & 5749 & -- & 5733 & Tai 100$\times$1000 no.~1 & 522298 & 533080 & -- & 523822\\
DMU70 & 5633 & 5868 & -- & 5855 & Tai 100$\times$1000 no.~5 & 517728 & 529580 & -- & 523714\\
DMU71 & 6129 & 6206 & -- & 6201 & Tai 100$\times$1000 no.~6 & 522907 & 534969 & -- & 523440\\
DMU73 & 6107 & 6132 & -- & 6121 & Tai 100$\times$1000 no.~7 & 522537 & 534974 & -- & 525027\\
DMU75 & 6123 & 6186 & -- & 6162 & Tai 100$\times$1000 no.~10 & 521766 & 529918 & -- & 524163\\
DMU76 & 6479 & 6708 & -- & 6705 & Tai 1000$\times$1000 no.~1 & 549392 & 811195 & 563692 & 795381\\
DMU77 & 6520 & 6739 & -- & 6723 & Tai 1000$\times$1000 no.~2 & 549043 & 813044 & 563143 & 795841\\
DMU78 & 6643 & 6744 & -- & 6723 & Tai 1000$\times$1000 no.~3 & 552580 & 811269 & 564176 & 796165\\
DMU79 & 6720 & 6899 & -- & 6876 & Tai 1000$\times$1000 no.~4 & 547670 & 809549 & 563214 & 793999\\
Ta49 & 1938 & 1960 & -- & 1958 & Tai 1000$\times$1000 no.~5 & 545193 & 811467 & 563969 & 796699\\
Tai 100$\times$100 no.~1 & 62843 & 76926 & -- & 75452 & Tai 1000$\times$1000 no.~6 & 547286 & 813117 & 562385 & 793604\\
Tai 100$\times$100 no.~2 & 62814 & 76613 & -- & 75046 & Tai 1000$\times$1000 no.~7 & 545877 & 809043 & 563225 & 795056\\
Tai 100$\times$100 no.~3 & 61533 & 76607 & 61741 & 75020 & Tai 1000$\times$1000 no.~8 & 549220 & 812442 & 563633 & 796061\\
Tai 100$\times$100 no.~4 & 64742 & 78604 & -- & 76552 & Tai 1000$\times$1000 no.~9 & 543559 & 810111 & 562585 & 795042\\
Tai 100$\times$100 no.~5 & 61766 & 77297 & 62917 & 75852 & Tai 1000$\times$1000 no.~10 & 549075 & 809421 & 561921 & 793531\\
\midrule
\multicolumn{10}{@{}l}{\textbf{FJSP}}\\
Rdata abz7 & 497 & 522 & 505 & 521 & Behnke39$^{\ast}$ & 384 & 389 & -- & 384\\
Rdata abz8 & 509 & 535 & 517 & -- & Behnke53$^{\ddagger}$ & 211 & 215 & -- & 212\\
Vdata abz8$^{\ast}$ & 506 & 507 & -- & 506 & Behnke55$^{\ast}$ & 221 & 223 & -- & 221\\
Behnke11 & 223 & 228 & -- & 226 & Behnke56$^{\ast}$ & 384 & 390 & -- & 384\\
Behnke12 & 213 & 219 & -- & 215 & Behnke57 & 385 & 390 & -- & 387\\
Behnke13$^{\ddagger}$ & 223 & 229 & -- & 224 & Behnke58$^{\ast}$ & 392 & 397 & -- & 392\\
Behnke14 & 221 & 230 & -- & 226 & Behnke59 & 392 & 398 & -- & 394\\
Behnke15 & 219 & 228 & -- & 224 & DPP11a & 2019 & 2037 & 2020 & 2034\\
Behnke16 & 391 & 412 & 393 & 397 & DPP12a & 1969 & 1984 & 1970 & 1982\\
Behnke17 & 392 & 401 & -- & 396 & DPP13a & 2206 & 2236 & -- & 2227\\
Behnke18 & 390 & 396 & 391 & 393 & DPP16a & 2202 & 2231 & -- & 2222\\
Behnke19 & 395 & 400 & 396 & 399 & DPP18a & 2057 & 2070 & -- & 2068\\
Behnke20 & 391 & 398 & 393 & 396 & Rdata la21 & 809 & 825 & 814 & --\\
Behnke34$^{\ast}$ & 219 & 223 & -- & 219 & Rdata la23 & 820 & 831 & 823 & --\\
Behnke35 & 211 & 214 & -- & 213 & Rdata la24 & 780 & 795 & 785 & --\\
Behnke36$^{\ddagger}$ & 381 & 388 & -- & 382 & Rdata la30 & 1068 & 1071 & -- & 1070\\
Behnke37$^{\ast}$ & 387 & 391 & -- & 387 & Mk10 & 189 & 193 & -- & 192\\
\midrule
\multicolumn{10}{@{}l}{\textbf{FJSP-SDST}}\\
la06$^{\ast}$ & 864 & 945 & 943 & 943 & la12$^{\ast}$ & 960 & 1062 & 1062 & --\\
la07$^{\ast}$ & 762 & 902 & 893 & 893 & la13$^{\ast}$ & 1065 & 1172 & 1163 & 1163\\
la08$^{\ast}$ & 845 & 940 & 937 & 937 & la14$^{\ast}$ & 1125 & 1234 & 1217 & 1217\\
la09$^{\ast}$ & 878 & 984 & 984 & -- & la15$^{\ast}$ & 1153 & 1258 & 1229 & 1229\\
la11$^{\ast}$ & 1104 & 1232 & 1216 & 1216 &  &  &  &  & \\
\bottomrule
\end{tabular*}
\par\smallskip\raggedright\scriptsize A dash means that we did not improve this bound. $^{\ast}$Closed: the bounds meet when our improvements are applied to the reference values. $^{\ddagger}$Closed with a lower bound raised publicly after the snapshot (224, 382, and 212). $^{\dagger}$The schedule reaches the lower bound, but the optimum was known by construction, so the instance is not counted as closed (Section~\ref{sec:large}). Tai $n\times m$ denotes the Taillard-type instances with $n$ jobs and $m$ machines (\texttt{tai\_n\_m\_k} for no.~$k$). DCT is \texttt{dct-short-1000-100000-1}.
\end{table*}

\section{What Earlier Studies Reported}
\label{sec:history}
We selected six peer-reviewed studies that explicitly count improved bounds. They cover the JSP and the FJSP, an LLM-based search, and two methods for proving lower bounds. We retain each paper's benchmark set and reference values. Some authors tested full suites, while others selected only open instances. Each count refers to the benchmark and reference values used at publication.

\begin{table}[H]
\caption{Improved bounds reported in earlier studies}
\label{tab:prior}
\centering\footnotesize
\renewcommand{\arraystretch}{1.1}
\begin{tabular*}{\columnwidth}{@{\extracolsep{\fill}}p{.26\columnwidth} p{.24\columnwidth} p{.38\columnwidth}@{}}
\toprule
Study & Scope & Reported result\\
\midrule
\href{https://doi.org/10.1080/24725854.2025.2532071}{Li \emph{et al.}}, IISE Trans., 2026 & 185 JSP instances & 13 new upper bounds across four sets.\\
\href{https://doi.org/10.1609/aaai.v33i01.33012262}{Ding \emph{et al.}}, AAAI, 2019 & 313 FJSP instances & 10 new record upper bounds in Table~6.\\
\href{https://doi.org/10.1080/00207543.2025.2508336}{Xie \emph{et al.}}, Int. J. Prod. Res., 2025 & BRdata, BCdata, DPdata & 1 new upper bound on DPdata 06a.\\
\href{https://doi.org/10.24963/ijcai.2025/966}{Zhang \emph{et al.}}, IJCAI, 2025 & 20 SDST-HUdata instances & 9 new upper bounds for the FJSP-SDST.\\
\href{https://doi.org/10.1016/j.cor.2024.106964}{Yuraszeck \emph{et al.}}, Comput. Oper. Res., 2025 & 80 open JSP instances & 7 new lower bounds and 1 proof of optimality.\\
\href{https://doi.org/10.1016/j.cie.2025.111413}{Heinz \emph{et al.}}, Comput. Ind. Eng., 2025 & 84 open JSP instances & 78 improved lower bounds using a 900-second limit per instance.\\
\bottomrule
\end{tabular*}
\par\smallskip\raggedright\footnotesize Author names link to the publications. Dates follow the journal or conference year. Li \emph{et al.} appeared online in 2025. The lower-bound and optimality counts can overlap.
\end{table}

\subsection{Counting FJSP Records}
Ding \emph{et al.} report 47 improvements in their abstract and separately identify ten record schedules in Table~6. We use the ten explicit records in Table~\ref{tab:prior}. These include a reduction from 524 to 522 on Hurink Rdata abz7. Our archive contains a schedule of 521 and a checked lower bound of 505 for this variant. It remains open. For DPdata 06a the one-hour result of 2181 in Ding \emph{et al.}, Table~1, became the comparison value for the 2178 reported in Xie \emph{et al.}, Table~9.

The nine records reported by Zhang \emph{et al.} in \href{https://www.ijcai.org/proceedings/2025/0966.pdf\#page=7}{Table~4} concern the FJSP-SDST. We count distinct instances across the two LLM configurations. They are separate from the FJSP records above. Appendix~\ref{app:sdst} describes our work on the same benchmark.

\section{Details on the FJSP-SDST}
\label{app:sdst}
Section~\ref{sec:sdst} reports our results on SDST-HUdata, which adds sequence-dependent setup times to the Hurink instances la01--la20 and was used by \href{https://doi.org/10.1609/icaps.v23i1.13542}{Gonz\'alez \emph{et al.}} and Zhang \emph{et al.} Two Codex agents running Astra 6 worked on the upper and the lower bounds of the nine open instances. Their instructions followed the template of Listing~\ref{lst:shared} with the problem class FJSP-SDST. They stated the setup semantics (a setup may precede the arrival of the job, the setup matrix is indexed by job, and there is no initial setup), gave the setup formula $s_{ij}=10((j-i)\bmod5)$, and asked the agents to exploit the five cyclic families. They named NS4S, the memetic algorithm of Gonz\'alez \emph{et al.}, and the thesis of Boonstoppel as starting literature. The upper-bound instructions treated the default OptalCP schedules as free warm starts rather than results and counted an improvement only if a designed method beat the plain solver under a matched budget. The lower-bound instructions required a certificate for the complete instance and a dedicated checker with tests on tiny exact cases and on invalid refutations of fixed routings. Each agent could use 32 physical cores for at most 24 hours, with at most eight cores per instance and 3,600 seconds per solve; the upper-bound agent ran for about 14 hours and the lower-bound agent for about 23 hours. Table~\ref{tab:sdst} compares the published upper bounds with $C^*$. Its NS4S values are the best in \href{https://www.ijcai.org/proceedings/2025/0966.pdf\#page=7}{Table~4} of Zhang \emph{et al.}, and its CPO and OR-Tools values come from \href{https://publications.tno.nl/publication/34644851/witjatDq/TNO-2025-S11512.pdf\#page=68}{Table~B.4} of Boonstoppel's thesis, where the instance numbers are 20 higher.

\subsection{Setup Labels in Search and Proof}
On SDST-HUdata, both agents built on one representation of the cyclic setups. Along the sequence of a machine, each operation receives a label $k$: the first operation receives the family of its job, $j\bmod5$, and each transition from $a$ to $b$ adds $s_{ab}/10$. The labels never decrease, each is congruent to its job's family modulo five, and consecutive operations of the same family share a label. The total setup time incurred between two operations of the sequence equals ten times the difference of their labels. Machine $m$ with assigned workload $W_m$ can therefore finish by $H$ only if
\begin{equation}
 k_{\mathrm{last}}-k_{\mathrm{first}}\le\left\lfloor (H-W_m)/10\right\rfloor.\label{eq:applabels}
\end{equation}

The upper-bound agent used (\ref{eq:applabels}) to screen machine assignments and searched over labels instead of permutations. Subtracting $10k$ from the start time of an operation removes the setup time spent before it, so the program could accumulate the work that must precede each label, forward and backward in time, as in a single-machine problem with release dates. The cold-start program first tried the 16 assignments with the smallest sums of squared machine loads, alternating forward and backward time, at trial horizons slightly above the mean machine load, which it sometimes lowered at random. In the second half of its budget, it opened all assignments and resumed unfinished branches to find shorter schedules.

The lower-bound agent used the same labels in its proofs. It enumerated every machine assignment, 2,048 to 16,384 per instance. An assignment was excluded at once if one machine could not process its operations within the release and tail times implied by the jobs. Otherwise, the program propagated intervals of labels and start times across machines, using the work that must be processed before and after each label, the job precedences, and (\ref{eq:applabels}), and it branched on label residues and integer start times. The certificate records each split and each contradicted leaf, and the checker rebuilds the intervals from the raw instance before verifying every leaf. Excluding $H=C^*-1$ for every assignment proves the bound $C^*$. The single-machine test alone raised the nine lower bounds by 387 units in total; the remaining 501 units came from propagation and branching.

\begin{table*}[!t]
\caption{Cold-start runs and certificates on the nine SDST-HUdata instances}
\label{tab:sdstcold}
\centering\footnotesize
\begin{tabular*}{\textwidth}{@{\extracolsep{\fill}}lrrrrrrrr@{}}
\toprule
& & \multicolumn{3}{c}{First hit of $C^*$ (s)} & \multicolumn{4}{c}{Certificate excluding $C^*-1$}\\
\cmidrule(lr){3-5}\cmidrule(l){6-9}
Instance & $C^*$ & Seed 0 & Seed 17 & Seed 91 & Assignments & Shards & Tree nodes & Replay (s)\\
\midrule
la06 & 943 & 0.18 & 1.91 & 1.21 & 2{,}048 & 4 & 303{,}234 & 3.1\\
la07 & 893 & 22.11 & 32.74 & 24.98 & 2{,}048 & 4 & 2{,}470{,}362 & 15.8\\
la08 & 937 & 0.64 & 1.73 & 0.81 & 2{,}048 & 1 & 36{,}494 & 1.1\\
la09 & 984 & 0.19 & 0.34 & 0.29 & 2{,}048 & 3 & 80{,}460 & 1.0\\
la11 & 1216 & 43.18 & 654.92 & 182.48 & 8{,}192 & 4 & 31{,}129{,}996 & 375.6\\
la12 & 1062 & 3.99 & 2.64 & 3.08 & 16{,}384 & 4 & 2{,}163{,}364 & 38.4\\
la13 & 1163 & 83.10 & 92.11 & 103.63 & 16{,}384 & 4 & 20{,}696{,}996 & 286.8\\
la14 & 1217 & 8.43 & 1.84 & 3.43 & 8{,}192 & 5 & 853{,}448 & 8.7\\
la15 & 1229 & 147.85 & 79.37 & 92.19 & 8{,}192 & 8 & 5{,}641{,}860 & 125.0\\
\midrule
Total & & & & & 65{,}536 & 37 & 63{,}376{,}214 & \\
\bottomrule
\end{tabular*}
\par\smallskip\raggedright\scriptsize Every cold-start run reached $C^*$. Replay is the wall-clock time of the final certificate check, including compilation, on one to four physical cores per instance. It excludes the search that produced the certificate.
\end{table*}

\subsection{Repeated Cold Starts}
Table~\ref{tab:sdstcold} gives the first-hit times of the 27 cold-start runs summarized in Section~\ref{sec:sdst}. Each run had 900 seconds on eight physical cores. The agent's program received the raw instance and its hash but no schedule, machine assignment, or target value; it generated its candidate assignments, trial horizons, and ordering itself. The first-hit time is the time from the start of a run to the first output of a schedule of length $C^*$, read from the log after $C^*$ was known. Seventeen runs reached $C^*$ in the first phase of the program and ten in its second phase. Over the 27 runs, the program used 10.98 core-hours.

\subsection{Certificates and Their Checker}
Table~\ref{tab:sdstcold} also gives the size of each certificate. The checker reads the raw instance files and verifies, entry by entry, that every machine uses the cyclic setup matrix and that alternative machines of an operation have equal durations. It enumerates the full Cartesian product of eligible machines, splits it into shards by index modulo the number of shards, and checks every assignment at horizon $C^*-1$. It requires every proof tree to be complete and every file to end exactly where the tree ends. Each leaf must show an overload, a derived contradiction, or a contradicted ancestor, and each branch must cover both sides of an integer time split or a congruent label split. Because all lags in the precedence inequalities are integers, rounding real start times down preserves feasibility, so integer horizons suffice.

The lower-bound agent wrote this checker, separately from its search code, and it shares the proof format with the search. We reviewed its source, rebuilt it in a separate directory, and ran it under supervision. Before the final run, it rejected four invalid refutations of a feasible assignment for each instance and five further corrupted certificates. Its first version omitted overloads that occur before any propagation from its summary count and therefore rejected la12. The corrected version counts these overloads from the original durations, and the final run checked all nine instances with it. The same step recomputed 60 schedules: the nine OptalCP baselines, 24 schedules submitted by the agents, and the 27 cold-start repeats. The lower-bound agent also stated each bound as a theorem in Lean~4 that proves the label model equivalent to the original setup semantics and the propagation and branching rules sound, but for the large proof trees these theorems take the results of compiled replays as premises, so we treat the formalization as a supplementary check and base the bounds on the certificate checker.

\end{multicols}
\raggedbottom
\section{Core Instructions of the Four Agents}\label{app:instructions}
Each combination of problem class (JSP or FJSP) and bound direction had one Codex agent running Astra 6 on 32 CPU cores for 168 hours in total.

\promptsection{A Shared Template and Acceptance Criteria}
\enlargethispage{-2\baselineskip}
The instructions of the four agents share most of their content. We condensed them into one template (Listing~\ref{lst:shared}) with two slots, [PROBLEM] (JSP or FJSP) and [BOUND] (upper or lower), and one acceptance criterion for upper bounds (UB, Listing~\ref{lst:ub}) and one for lower bounds (LB, Listing~\ref{lst:lb}). We removed file paths, dates, account rules and housekeeping instructions, and normalized the formatting. The research loop in Listing~\ref{lst:shared} also spells out a rule that the agents followed during the runs: no new experiment repeats a case that a stored exclusion already rules out. Listing~\ref{lst:lb} states what a restricted search or a timeout can establish.

\begin{promptsample}{Template for all four agents}{lst:shared}
# Mission
Conduct a sustained experimental research campaign on the [PROBLEM] benchmark, minimizing makespan. For every open target, aim to establish a strictly better [BOUND] than the starting accepted bound, then keep narrowing the gap and close instances where possible. Different targets may use different methods, budgets, seeds and warm starts. Prioritize the number of instances improved, then further gap reduction and closures.

# Targets and reference values
Start from the fixed list of targets that were open at the start, and keep every target in the coverage table, whether unattempted, unchanged, failed, improved or closed. Keep the starting accepted bound, the current accepted bound, any historical incumbent, the best result verified in this campaign, and the latest public record separate. A new record claim must beat the latest verified public reference as well as improve the accepted bound. Imported public or historical results may serve as inputs but are not new results of the campaign.

# Research loop
Use the internet to search the literature, read papers and official solver manuals, inspect public implementations, and check newer benchmark results. Start with small correctness checks and a reproducible baseline.
For each iteration, diagnose the current limitation from the logs, state a hypothesis with a measurable comparison, implement a new version while preserving its predecessor, and test correctness on small cases. Screen the change against its predecessor under matched seeds and budgets, and validate promising changes on further seeds or instances. Record failed ideas and why they failed. Before each new experiment, consult this record and do not select one that a stored exclusion already rules out. Existing solvers may serve as components of a designed method, but direct solver runs alone do not satisfy the objective.

# Resources and continuity
Count runtime across all sessions toward the cumulative budget of 168 hours on the 32 allocated CPU cores. Give every experiment finite time and memory limits, use at most eight physical cores for a single instance, and keep a record of every attempt, including failures. Save the campaign state (coverage table, experiment log, checkpoint, running processes) after each batch and each accepted improvement, and verify it before resuming.
Do not stop after writing a plan, running a baseline, or finding one improvement. Continue while the budget permits and productive experiments remain. At a stop, report the numbers of attempted, improved, closed, unchanged, failed and unattempted targets, with negative results and resource use.
\end{promptsample}

\begin{promptsample}{Acceptance criteria for upper bounds (JSP and FJSP)}{lst:ub}
# Target
For each target, aim for new UB < starting accepted UB, and keep reducing it toward the best valid LB. A verified UB == LB closes the instance.

# Verification
Every claimed UB must be a complete schedule for the original instance. Reconstruct operation coverage, machine eligibility, precedence, acyclicity and the makespan independently, and never accept a solver's objective log without its schedule. Quarantine and investigate any schedule below the accepted LB.

# Provenance and budget
Prefer locally reproducible schedules, and keep the code, seed, configuration, initialization, resource use and verification evidence for each improvement. Public warm starts remain allowed. They are free inputs: record their source, verify their feasibility, and charge only the current run. Never present a published schedule as one found by your own program.
Each independent solve may use at most 3,600 seconds, including every stage of the run. Shorter screens remain valid.
\end{promptsample}

\begin{promptsample}{Acceptance criteria for lower bounds (JSP and FJSP)}{lst:lb}
# Target
For each target, aim for new LB > starting accepted LB, and keep increasing it toward the best verified UB. A valid LB == UB proves optimality and closes the instance. Infeasibility at H = L gives one unit of improvement, and infeasibility at one unit below U closes a target when U is backed by a valid schedule.

# Validity
Define a transformation R(I,H) and justify why every original schedule with makespan <= H maps to a feasible solution of R(I,H), including all added constraints. Then R(I,H) infeasible implies optimum >= H+1.
Every bound must apply to the complete original instance. Fixing a routing, a machine order, start times or a neighborhood restricts the feasible set and cannot alone prove a global bound. Timeout, UNKNOWN, or failure to find a schedule is not proof of infeasibility, but a valid global dual bound returned before timeout may still be useful. Keep dual bounds and incumbent objectives separate, and investigate any bound exceeding a verified UB.

# Evidence
Record the verification of the model separately from the solver's conclusion and from the independent check of the certificate. Budget model generation, solving, proof production and checking separately.
\end{promptsample}

\promptsection{Strategies by Direction}
Listings~\ref{lst:jsp_ub}--\ref{lst:fjsp_lb} give only the search strategy of each direction. The goal follows from the template slots. In JSP, each operation has a fixed machine. In FJSP, the upper-bound search can change machine assignments, and the lower-bound proof must cover all eligible assignments.

\begin{promptsample}{JSP upper bound}{lst:jsp_ub}
# Research strategy
Explore critical path and critical block neighborhoods, tabu or iterated local search, adaptive perturbation and restarts, elite solution recombination, large neighborhood search, CP/MIP repair, exact restricted subproblems, and per instance portfolios. Use a CP solver as a component of a designed hybrid method, for example to repair neighborhoods selected by your own search, or to run large neighborhood search on the full model from tabu generated elite schedules with complete schedule feedback. Compare the hybrid with its predecessor under matched total costs.
Preserve fixed machine assignments, job precedence and all instance specific features, including repeated machine visits and zero duration operations. For large instances, measure initialization, incremental evaluation, candidate generation and memory before committing to an expensive neighborhood.
\end{promptsample}

\begin{promptsample}{FJSP upper bound}{lst:fjsp_ub}
# Research strategy
Explore joint machine assignment and sequencing search, critical path and critical block neighborhoods, assignment changes with schedule repair, tabu or iterated local search, large neighborhood search, CP/MIP subproblems, and portfolios. Preserve every eligible machine and its processing time. Investigate whether assignment decisions, sequencing, or their interaction prevents further improvement, and design moves that address that bottleneck.
\end{promptsample}

\begin{promptsample}{JSP lower bound}{lst:jsp_lb}
# Research strategy
Investigate disjunctive and time indexed formulations, machine and job workload bounds, precedence propagation, energetic reasoning, valid inequalities, decomposition, and combinations of relaxations. Preserve the original fixed machine assignment and every precedence constraint. Prove the validity of any added cut or reduction for the full feasible set, including any symmetry breaking argument used to remove schedules.
\end{promptsample}

\begin{promptsample}{FJSP lower bound}{lst:fjsp_lb}
# Research strategy
Start with a complete flexible interval model and a compact assignment/load relaxation as complementary baselines. Then develop and evaluate (1) fractional or integer assignment with machine capacities and job workloads, (2) valid head/tail windows, machine option filtering and energy inequalities coupled to the assignment, (3) complete CP, CP SAT or MILP infeasibility at a given horizon and global objective bounds, and (4) valid decomposition, pricing, Lagrangian bounds or adaptive relaxations when diagnostics show the weakness of the simpler models.
Account for every eligible machine and its processing time. Validate soundness on tiny exact cases and on counterexamples to invalid fixed routing arguments. Diagnose each target instead of repeatedly increasing the timeout of a failed method.
\end{promptsample}

\clearpage
\section{Optimal Schedule Matrices}\label{sec:matrices}
\definecolor{matrixblue}{HTML}{153553}
\noindent This section prints the ten FJSP schedules in Table~\ref{tab:cases} (left). Rows follow the job order in the benchmark. For operation $k$ of job $j$, read row $j$, column $k$ in the left block for the machine and in the right block for the start time. Jobs, operations, and machines are numbered from 1. Time starts at 0. A dash marks an operation absent from the job. For example, the first operation of job 1 in Vdata abz8 runs on machine 1 from time 0 to time 19. Processing times come from the benchmark instances.
\par\medskip
\pdfbookmark[2]{Vdata abz8}{matrix-abz8vdata}\noindent{\color{matrixblue}\bfseries Vdata abz8}\hfill 20 jobs\quad 15 machines\quad $C^*=506$\par
\vspace{3pt}\begingroup\fontsize{8}{9.55}\selectfont\setlength{\tabcolsep}{0pt}
\noindent
\begin{tabular*}{\linewidth}{@{\extracolsep{\fill}}r@{\hspace{4pt}}*{15}{r}@{\hspace{9pt}}*{15}{r}@{}}
\toprule
& \multicolumn{15}{c}{\textbf{Machine}} & \multicolumn{15}{c}{\textbf{Start time}}\\
\cmidrule(lr){2-16}\cmidrule(l){17-31}
\textbf{Job} & \makebox[10pt][r]{1} & \makebox[10pt][r]{2} & \makebox[10pt][r]{3} & \makebox[10pt][r]{4} & \makebox[10pt][r]{5} & \makebox[10pt][r]{6} & \makebox[10pt][r]{7} & \makebox[10pt][r]{8} & \makebox[10pt][r]{9} & \makebox[10pt][r]{10} & \makebox[10pt][r]{11} & \makebox[10pt][r]{12} & \makebox[10pt][r]{13} & \makebox[10pt][r]{14} & \makebox[10pt][r]{15} & \makebox[14pt][r]{1} & \makebox[14pt][r]{2} & \makebox[14pt][r]{3} & \makebox[14pt][r]{4} & \makebox[14pt][r]{5} & \makebox[14pt][r]{6} & \makebox[14pt][r]{7} & \makebox[14pt][r]{8} & \makebox[14pt][r]{9} & \makebox[14pt][r]{10} & \makebox[14pt][r]{11} & \makebox[14pt][r]{12} & \makebox[14pt][r]{13} & \makebox[14pt][r]{14} & \makebox[14pt][r]{15}\\
\midrule
\textcolor{matrixblue}{\textbf{1}} & 1 & 9 & 8 & 8 & 9 & 14 & 14 & 14 & 15 & 15 & 7 & 10 & 13 & 5 & 12 & 0 & 19 & 54 & 86 & 105 & 144 & 178 & 203 & 249 & 289 & 342 & 374 & 405 & 454 & 493\\
\textcolor{matrixblue}{\textbf{2}} & 14 & 11 & 5 & 14 & 4 & 13 & 1 & 7 & 7 & 12 & 8 & 11 & 9 & 11 & 5 & 11 & 38 & 95 & 132 & 146 & 173 & 212 & 245 & 284 & 315 & 337 & 366 & 402 & 451 & 480\\
\textcolor{matrixblue}{\textbf{3}} & 5 & 3 & 15 & 6 & 11 & 2 & 5 & 13 & 8 & 9 & 9 & 15 & 5 & 5 & 13 & 0 & 28 & 57 & 84 & 133 & 165 & 181 & 230 & 250 & 279 & 318 & 356 & 396 & 434 & 475\\
\textcolor{matrixblue}{\textbf{4}} & 12 & 5 & 5 & 6 & 8 & 1 & 7 & 9 & 14 & 1 & 2 & 11 & 11 & 10 & 1 & 0 & 25 & 61 & 124 & 150 & 189 & 204 & 218 & 252 & 270 & 292 & 327 & 386 & 426 & 469\\
\textcolor{matrixblue}{\textbf{5}} & 2 & 2 & 11 & 4 & 5 & 1 & 4 & 11 & 3 & 1 & 4 & 4 & 3 & 14 & 4 & 11 & 43 & 74 & 120 & 133 & 166 & 190 & 214 & 236 & 288 & 331 & 371 & 416 & 430 & 490\\
\bottomrule\end{tabular*}\par\endgroup
\medskip
\vspace{9pt}
\pdfbookmark[2]{Behnke13}{matrix-behnke13}\noindent{\color{matrixblue}\bfseries Behnke13}\hfill 50 jobs\quad 20 machines\quad $C^*=224$\par\nopagebreak
\vspace{3pt}\begingroup\fontsize{6.6}{8.7}\selectfont\setlength{\tabcolsep}{0pt}\noindent
\begin{tabular*}{\linewidth}{@{\extracolsep{\fill}}r@{\hspace{3pt}}*{5}{r}@{\hspace{3pt}}*{5}{r}@{\hspace{10pt}}r@{\hspace{3pt}}*{5}{r}@{\hspace{3pt}}*{5}{r}@{\hspace{10pt}}r@{\hspace{3pt}}*{5}{r}@{\hspace{3pt}}*{5}{r}@{\hspace{10pt}}r@{\hspace{3pt}}*{5}{r}@{\hspace{3pt}}*{5}{r}@{}}
\toprule
& \multicolumn{5}{c}{\textbf{Machine}} & \multicolumn{5}{c}{\textbf{Start time}} & & \multicolumn{5}{c}{\textbf{Machine}} & \multicolumn{5}{c}{\textbf{Start time}} & & \multicolumn{5}{c}{\textbf{Machine}} & \multicolumn{5}{c}{\textbf{Start time}} & & \multicolumn{5}{c}{\textbf{Machine}} & \multicolumn{5}{c}{\textbf{Start time}}\\
\cmidrule(lr){2-6}\cmidrule(lr){7-11}\cmidrule(lr){13-17}\cmidrule(lr){18-22}\cmidrule(lr){24-28}\cmidrule(lr){29-33}\cmidrule(lr){35-39}\cmidrule(lr){40-44}
\textbf{Job} & 1 & 2 & 3 & 4 & 5 & 1 & 2 & 3 & 4 & 5 & \textbf{Job} & 1 & 2 & 3 & 4 & 5 & 1 & 2 & 3 & 4 & 5 & \textbf{Job} & 1 & 2 & 3 & 4 & 5 & 1 & 2 & 3 & 4 & 5 & \textbf{Job} & 1 & 2 & 3 & 4 & 5 & 1 & 2 & 3 & 4 & 5\\
\midrule
\textcolor{matrixblue}{\textbf{1}} & 2 & 8 & 8 & 9 & 17 & 159 & 180 & 191 & 201 & 213 & \textcolor{matrixblue}{\textbf{14}} & 3 & 7 & 5 & 14 & 19 & 95 & 124 & 141 & 154 & 167 & \textcolor{matrixblue}{\textbf{27}} & 1 & 12 & 16 & 6 & 18 & 113 & 125 & 146 & 163 & 173 & \textcolor{matrixblue}{\textbf{39}} & 3 & 8 & 10 & 15 & 19 & 45 & 69 & 86 & 112 & 130\\
\textcolor{matrixblue}{\textbf{2}} & 1 & 6 & 15 & 14 & 17 & 0 & 10 & 20 & 32 & 44 & \textcolor{matrixblue}{\textbf{15}} & 1 & 9 & 7 & 7 & 20 & 125 & 140 & 152 & 167 & 178 & \textcolor{matrixblue}{\textbf{28}} & 4 & 5 & 10 & 7 & 18 & 0 & 10 & 20 & 32 & 42 & \textcolor{matrixblue}{\textbf{40}} & 4 & 11 & 14 & 5 & 20 & 45 & 62 & 72 & 82 & 96\\
\bottomrule\end{tabular*}\par\endgroup
\vspace{9pt}
\pdfbookmark[2]{Behnke34}{matrix-behnke34}\noindent{\color{matrixblue}\bfseries Behnke34}\hfill 50 jobs\quad 40 machines\quad $C^*=219$\par\nopagebreak
\vspace{3pt}\begingroup\fontsize{6.6}{8.7}\selectfont\setlength{\tabcolsep}{0pt}\noindent
\begin{tabular*}{\linewidth}{@{\extracolsep{\fill}}r@{\hspace{3pt}}*{5}{r}@{\hspace{3pt}}*{5}{r}@{\hspace{10pt}}r@{\hspace{3pt}}*{5}{r}@{\hspace{3pt}}*{5}{r}@{\hspace{10pt}}r@{\hspace{3pt}}*{5}{r}@{\hspace{3pt}}*{5}{r}@{\hspace{10pt}}r@{\hspace{3pt}}*{5}{r}@{\hspace{3pt}}*{5}{r}@{}}
\toprule
& \multicolumn{5}{c}{\textbf{Machine}} & \multicolumn{5}{c}{\textbf{Start time}} & & \multicolumn{5}{c}{\textbf{Machine}} & \multicolumn{5}{c}{\textbf{Start time}} & & \multicolumn{5}{c}{\textbf{Machine}} & \multicolumn{5}{c}{\textbf{Start time}} & & \multicolumn{5}{c}{\textbf{Machine}} & \multicolumn{5}{c}{\textbf{Start time}}\\
\cmidrule(lr){2-6}\cmidrule(lr){7-11}\cmidrule(lr){13-17}\cmidrule(lr){18-22}\cmidrule(lr){24-28}\cmidrule(lr){29-33}\cmidrule(lr){35-39}\cmidrule(lr){40-44}
\textbf{Job} & 1 & 2 & 3 & 4 & 5 & 1 & 2 & 3 & 4 & 5 & \textbf{Job} & 1 & 2 & 3 & 4 & 5 & 1 & 2 & 3 & 4 & 5 & \textbf{Job} & 1 & 2 & 3 & 4 & 5 & 1 & 2 & 3 & 4 & 5 & \textbf{Job} & 1 & 2 & 3 & 4 & 5 & 1 & 2 & 3 & 4 & 5\\
\midrule
\textcolor{matrixblue}{\textbf{1}} & 2 & 21 & 18 & 34 & 38 & 48 & 58 & 68 & 79 & 96 & \textcolor{matrixblue}{\textbf{14}} & 4 & 34 & 29 & 25 & 40 & 26 & 38 & 48 & 58 & 75 & \textcolor{matrixblue}{\textbf{27}} & 3 & 24 & 26 & 18 & 38 & 78 & 94 & 107 & 122 & 132 & \textcolor{matrixblue}{\textbf{39}} & 3 & 17 & 5 & 6 & 40 & 66 & 91 & 101 & 113 & 125\\
\textcolor{matrixblue}{\textbf{2}} & 2 & 34 & 19 & 10 & 37 & 27 & 48 & 59 & 69 & 81 & \textcolor{matrixblue}{\textbf{15}} & 3 & 11 & 35 & 10 & 37 & 51 & 66 & 83 & 94 & 106 & \textcolor{matrixblue}{\textbf{28}} & 3 & 27 & 5 & 29 & 39 & 26 & 48 & 59 & 72 & 86 & \textcolor{matrixblue}{\textbf{40}} & 4 & 35 & 15 & 7 & 40 & 11 & 26 & 39 & 50 & 60\\
\bottomrule\end{tabular*}\par\endgroup
\clearpage
\pdfbookmark[2]{Behnke53}{matrix-behnke53}\noindent{\color{matrixblue}\bfseries Behnke53}\hfill 50 jobs\quad 60 machines\quad $C^*=212$\par\nopagebreak
\vspace{3pt}\begingroup\fontsize{6.6}{8.7}\selectfont\setlength{\tabcolsep}{0pt}\noindent
\begin{tabular*}{\linewidth}{@{\extracolsep{\fill}}r@{\hspace{3pt}}*{5}{r}@{\hspace{3pt}}*{5}{r}@{\hspace{10pt}}r@{\hspace{3pt}}*{5}{r}@{\hspace{3pt}}*{5}{r}@{\hspace{10pt}}r@{\hspace{3pt}}*{5}{r}@{\hspace{3pt}}*{5}{r}@{\hspace{10pt}}r@{\hspace{3pt}}*{5}{r}@{\hspace{3pt}}*{5}{r}@{}}
\toprule
& \multicolumn{5}{c}{\textbf{Machine}} & \multicolumn{5}{c}{\textbf{Start time}} & & \multicolumn{5}{c}{\textbf{Machine}} & \multicolumn{5}{c}{\textbf{Start time}} & & \multicolumn{5}{c}{\textbf{Machine}} & \multicolumn{5}{c}{\textbf{Start time}} & & \multicolumn{5}{c}{\textbf{Machine}} & \multicolumn{5}{c}{\textbf{Start time}}\\
\cmidrule(lr){2-6}\cmidrule(lr){7-11}\cmidrule(lr){13-17}\cmidrule(lr){18-22}\cmidrule(lr){24-28}\cmidrule(lr){29-33}\cmidrule(lr){35-39}\cmidrule(lr){40-44}
\textbf{Job} & 1 & 2 & 3 & 4 & 5 & 1 & 2 & 3 & 4 & 5 & \textbf{Job} & 1 & 2 & 3 & 4 & 5 & 1 & 2 & 3 & 4 & 5 & \textbf{Job} & 1 & 2 & 3 & 4 & 5 & 1 & 2 & 3 & 4 & 5 & \textbf{Job} & 1 & 2 & 3 & 4 & 5 & 1 & 2 & 3 & 4 & 5\\
\midrule
\textcolor{matrixblue}{\textbf{1}} & 2 & 12 & 34 & 44 & 58 & 74 & 86 & 97 & 108 & 132 & \textcolor{matrixblue}{\textbf{14}} & 1 & 32 & 50 & 27 & 59 & 11 & 24 & 35 & 45 & 55 & \textcolor{matrixblue}{\textbf{27}} & 4 & 29 & 36 & 55 & 60 & 21 & 31 & 42 & 52 & 63 & \textcolor{matrixblue}{\textbf{39}} & 3 & 43 & 32 & 35 & 57 & 61 & 77 & 87 & 97 & 107\\
\textcolor{matrixblue}{\textbf{2}} & 3 & 5 & 37 & 41 & 60 & 147 & 170 & 180 & 190 & 201 & \textcolor{matrixblue}{\textbf{15}} & 2 & 14 & 55 & 10 & 57 & 86 & 96 & 112 & 140 & 175 & \textcolor{matrixblue}{\textbf{28}} & 1 & 40 & 53 & 9 & 60 & 49 & 59 & 69 & 80 & 93 & \textcolor{matrixblue}{\textbf{40}} & 2 & 17 & 30 & 35 & 58 & 0 & 10 & 20 & 30 & 40\\
\bottomrule\end{tabular*}\par\endgroup
\vspace{9pt}
\pdfbookmark[2]{Behnke55}{matrix-behnke55}\noindent{\color{matrixblue}\bfseries Behnke55}\hfill 50 jobs\quad 60 machines\quad $C^*=221$\par\nopagebreak
\vspace{3pt}\begingroup\fontsize{6.6}{8.7}\selectfont\setlength{\tabcolsep}{0pt}\noindent
\begin{tabular*}{\linewidth}{@{\extracolsep{\fill}}r@{\hspace{3pt}}*{5}{r}@{\hspace{3pt}}*{5}{r}@{\hspace{10pt}}r@{\hspace{3pt}}*{5}{r}@{\hspace{3pt}}*{5}{r}@{\hspace{10pt}}r@{\hspace{3pt}}*{5}{r}@{\hspace{3pt}}*{5}{r}@{\hspace{10pt}}r@{\hspace{3pt}}*{5}{r}@{\hspace{3pt}}*{5}{r}@{}}
\toprule
& \multicolumn{5}{c}{\textbf{Machine}} & \multicolumn{5}{c}{\textbf{Start time}} & & \multicolumn{5}{c}{\textbf{Machine}} & \multicolumn{5}{c}{\textbf{Start time}} & & \multicolumn{5}{c}{\textbf{Machine}} & \multicolumn{5}{c}{\textbf{Start time}} & & \multicolumn{5}{c}{\textbf{Machine}} & \multicolumn{5}{c}{\textbf{Start time}}\\
\cmidrule(lr){2-6}\cmidrule(lr){7-11}\cmidrule(lr){13-17}\cmidrule(lr){18-22}\cmidrule(lr){24-28}\cmidrule(lr){29-33}\cmidrule(lr){35-39}\cmidrule(lr){40-44}
\textbf{Job} & 1 & 2 & 3 & 4 & 5 & 1 & 2 & 3 & 4 & 5 & \textbf{Job} & 1 & 2 & 3 & 4 & 5 & 1 & 2 & 3 & 4 & 5 & \textbf{Job} & 1 & 2 & 3 & 4 & 5 & 1 & 2 & 3 & 4 & 5 & \textbf{Job} & 1 & 2 & 3 & 4 & 5 & 1 & 2 & 3 & 4 & 5\\
\midrule
\textcolor{matrixblue}{\textbf{1}} & 3 & 45 & 36 & 19 & 58 & 127 & 143 & 153 & 164 & 176 & \textcolor{matrixblue}{\textbf{14}} & 1 & 8 & 6 & 41 & 60 & 165 & 180 & 190 & 201 & 211 & \textcolor{matrixblue}{\textbf{27}} & 2 & 39 & 48 & 10 & 60 & 134 & 144 & 156 & 175 & 191 & \textcolor{matrixblue}{\textbf{39}} & 1 & 21 & 13 & 40 & 57 & 34 & 44 & 67 & 87 & 112\\
\textcolor{matrixblue}{\textbf{2}} & 4 & 30 & 37 & 40 & 59 & 65 & 81 & 91 & 101 & 114 & \textcolor{matrixblue}{\textbf{15}} & 4 & 37 & 14 & 33 & 57 & 146 & 167 & 179 & 189 & 200 & \textcolor{matrixblue}{\textbf{28}} & 1 & 25 & 24 & 15 & 58 & 80 & 101 & 112 & 123 & 138 & \textcolor{matrixblue}{\textbf{40}} & 4 & 47 & 13 & 44 & 57 & 13 & 23 & 33 & 44 & 65\\
\bottomrule\end{tabular*}\par\endgroup
\vspace{9pt}
\pdfbookmark[2]{Behnke36}{matrix-behnke36}\noindent{\color{matrixblue}\bfseries Behnke36}\hfill 100 jobs\quad 40 machines\quad $C^*=382$\par\nopagebreak
\vspace{3pt}\begingroup\fontsize{6.6}{9.9}\selectfont\setlength{\tabcolsep}{0pt}\noindent
\begin{tabular*}{\linewidth}{@{\extracolsep{\fill}}r@{\hspace{3pt}}*{5}{r}@{\hspace{3pt}}*{5}{r}@{\hspace{10pt}}r@{\hspace{3pt}}*{5}{r}@{\hspace{3pt}}*{5}{r}@{\hspace{10pt}}r@{\hspace{3pt}}*{5}{r}@{\hspace{3pt}}*{5}{r}@{\hspace{10pt}}r@{\hspace{3pt}}*{5}{r}@{\hspace{3pt}}*{5}{r}@{}}
\toprule
& \multicolumn{5}{c}{\textbf{Machine}} & \multicolumn{5}{c}{\textbf{Start time}} & & \multicolumn{5}{c}{\textbf{Machine}} & \multicolumn{5}{c}{\textbf{Start time}} & & \multicolumn{5}{c}{\textbf{Machine}} & \multicolumn{5}{c}{\textbf{Start time}} & & \multicolumn{5}{c}{\textbf{Machine}} & \multicolumn{5}{c}{\textbf{Start time}}\\
\cmidrule(lr){2-6}\cmidrule(lr){7-11}\cmidrule(lr){13-17}\cmidrule(lr){18-22}\cmidrule(lr){24-28}\cmidrule(lr){29-33}\cmidrule(lr){35-39}\cmidrule(lr){40-44}
\textbf{Job} & 1 & 2 & 3 & 4 & 5 & 1 & 2 & 3 & 4 & 5 & \textbf{Job} & 1 & 2 & 3 & 4 & 5 & 1 & 2 & 3 & 4 & 5 & \textbf{Job} & 1 & 2 & 3 & 4 & 5 & 1 & 2 & 3 & 4 & 5 & \textbf{Job} & 1 & 2 & 3 & 4 & 5 & 1 & 2 & 3 & 4 & 5\\
\midrule
\textcolor{matrixblue}{\textbf{1}} & 4 & 14 & 22 & 27 & 37 & 177 & 192 & 202 & 213 & 245 & \textcolor{matrixblue}{\textbf{26}} & 3 & 19 & 11 & 25 & 40 & 120 & 130 & 146 & 156 & 190 & \textcolor{matrixblue}{\textbf{51}} & 1 & 36 & 20 & 23 & 39 & 20 & 40 & 50 & 64 & 82 & \textcolor{matrixblue}{\textbf{76}} & 2 & 16 & 28 & 24 & 40 & 158 & 169 & 196 & 207 & 236\\
\textcolor{matrixblue}{\textbf{2}} & 3 & 30 & 33 & 9 & 38 & 326 & 340 & 350 & 360 & 370 & \textcolor{matrixblue}{\textbf{27}} & 1 & 19 & 25 & 5 & 38 & 66 & 77 & 88 & 98 & 132 & \textcolor{matrixblue}{\textbf{52}} & 4 & 30 & 35 & 5 & 37 & 258 & 277 & 287 & 301 & 328 & \textcolor{matrixblue}{\textbf{77}} & 3 & 28 & 13 & 11 & 37 & 0 & 11 & 21 & 32 & 42\\
\bottomrule\end{tabular*}\par\endgroup
\clearpage
\pdfbookmark[2]{Behnke37}{matrix-behnke37}\noindent{\color{matrixblue}\bfseries Behnke37}\hfill 100 jobs\quad 40 machines\quad $C^*=387$\par\nopagebreak
\vspace{3pt}\begingroup\fontsize{6.6}{9.9}\selectfont\setlength{\tabcolsep}{0pt}\noindent
\begin{tabular*}{\linewidth}{@{\extracolsep{\fill}}r@{\hspace{3pt}}*{5}{r}@{\hspace{3pt}}*{5}{r}@{\hspace{10pt}}r@{\hspace{3pt}}*{5}{r}@{\hspace{3pt}}*{5}{r}@{\hspace{10pt}}r@{\hspace{3pt}}*{5}{r}@{\hspace{3pt}}*{5}{r}@{\hspace{10pt}}r@{\hspace{3pt}}*{5}{r}@{\hspace{3pt}}*{5}{r}@{}}
\toprule
& \multicolumn{5}{c}{\textbf{Machine}} & \multicolumn{5}{c}{\textbf{Start time}} & & \multicolumn{5}{c}{\textbf{Machine}} & \multicolumn{5}{c}{\textbf{Start time}} & & \multicolumn{5}{c}{\textbf{Machine}} & \multicolumn{5}{c}{\textbf{Start time}} & & \multicolumn{5}{c}{\textbf{Machine}} & \multicolumn{5}{c}{\textbf{Start time}}\\
\cmidrule(lr){2-6}\cmidrule(lr){7-11}\cmidrule(lr){13-17}\cmidrule(lr){18-22}\cmidrule(lr){24-28}\cmidrule(lr){29-33}\cmidrule(lr){35-39}\cmidrule(lr){40-44}
\textbf{Job} & 1 & 2 & 3 & 4 & 5 & 1 & 2 & 3 & 4 & 5 & \textbf{Job} & 1 & 2 & 3 & 4 & 5 & 1 & 2 & 3 & 4 & 5 & \textbf{Job} & 1 & 2 & 3 & 4 & 5 & 1 & 2 & 3 & 4 & 5 & \textbf{Job} & 1 & 2 & 3 & 4 & 5 & 1 & 2 & 3 & 4 & 5\\
\midrule
\textcolor{matrixblue}{\textbf{1}} & 4 & 36 & 33 & 32 & 37 & 176 & 195 & 208 & 222 & 241 & \textcolor{matrixblue}{\textbf{26}} & 1 & 30 & 18 & 14 & 38 & 299 & 312 & 324 & 336 & 352 & \textcolor{matrixblue}{\textbf{51}} & 4 & 28 & 22 & 31 & 39 & 243 & 257 & 267 & 281 & 291 & \textcolor{matrixblue}{\textbf{76}} & 3 & 34 & 18 & 30 & 37 & 229 & 247 & 270 & 282 & 312\\
\textcolor{matrixblue}{\textbf{2}} & 1 & 7 & 25 & 36 & 39 & 128 & 139 & 149 & 160 & 170 & \textcolor{matrixblue}{\textbf{27}} & 4 & 36 & 35 & 34 & 40 & 298 & 313 & 324 & 334 & 354 & \textcolor{matrixblue}{\textbf{52}} & 4 & 23 & 29 & 5 & 38 & 84 & 95 & 105 & 128 & 154 & \textcolor{matrixblue}{\textbf{77}} & 2 & 34 & 25 & 12 & 39 & 220 & 231 & 247 & 269 & 281\\
\bottomrule\end{tabular*}\par\endgroup
\vspace{9pt}
\pdfbookmark[2]{Behnke39}{matrix-behnke39}\noindent{\color{matrixblue}\bfseries Behnke39}\hfill 100 jobs\quad 40 machines\quad $C^*=384$\par\nopagebreak
\vspace{3pt}\begingroup\fontsize{6.6}{9.9}\selectfont\setlength{\tabcolsep}{0pt}\noindent
\begin{tabular*}{\linewidth}{@{\extracolsep{\fill}}r@{\hspace{3pt}}*{5}{r}@{\hspace{3pt}}*{5}{r}@{\hspace{10pt}}r@{\hspace{3pt}}*{5}{r}@{\hspace{3pt}}*{5}{r}@{\hspace{10pt}}r@{\hspace{3pt}}*{5}{r}@{\hspace{3pt}}*{5}{r}@{\hspace{10pt}}r@{\hspace{3pt}}*{5}{r}@{\hspace{3pt}}*{5}{r}@{}}
\toprule
& \multicolumn{5}{c}{\textbf{Machine}} & \multicolumn{5}{c}{\textbf{Start time}} & & \multicolumn{5}{c}{\textbf{Machine}} & \multicolumn{5}{c}{\textbf{Start time}} & & \multicolumn{5}{c}{\textbf{Machine}} & \multicolumn{5}{c}{\textbf{Start time}} & & \multicolumn{5}{c}{\textbf{Machine}} & \multicolumn{5}{c}{\textbf{Start time}}\\
\cmidrule(lr){2-6}\cmidrule(lr){7-11}\cmidrule(lr){13-17}\cmidrule(lr){18-22}\cmidrule(lr){24-28}\cmidrule(lr){29-33}\cmidrule(lr){35-39}\cmidrule(lr){40-44}
\textbf{Job} & 1 & 2 & 3 & 4 & 5 & 1 & 2 & 3 & 4 & 5 & \textbf{Job} & 1 & 2 & 3 & 4 & 5 & 1 & 2 & 3 & 4 & 5 & \textbf{Job} & 1 & 2 & 3 & 4 & 5 & 1 & 2 & 3 & 4 & 5 & \textbf{Job} & 1 & 2 & 3 & 4 & 5 & 1 & 2 & 3 & 4 & 5\\
\midrule
\textcolor{matrixblue}{\textbf{1}} & 2 & 6 & 36 & 6 & 38 & 130 & 141 & 180 & 200 & 234 & \textcolor{matrixblue}{\textbf{26}} & 3 & 36 & 30 & 29 & 37 & 219 & 239 & 266 & 276 & 288 & \textcolor{matrixblue}{\textbf{51}} & 2 & 33 & 7 & 5 & 38 & 107 & 119 & 129 & 140 & 155 & \textcolor{matrixblue}{\textbf{76}} & 2 & 23 & 24 & 29 & 37 & 68 & 80 & 102 & 124 & 145\\
\textcolor{matrixblue}{\textbf{2}} & 1 & 19 & 27 & 29 & 38 & 202 & 225 & 251 & 264 & 294 & \textcolor{matrixblue}{\textbf{27}} & 1 & 13 & 20 & 9 & 40 & 158 & 187 & 197 & 207 & 236 & \textcolor{matrixblue}{\textbf{52}} & 4 & 9 & 32 & 25 & 38 & 161 & 172 & 186 & 196 & 211 & \textcolor{matrixblue}{\textbf{77}} & 4 & 32 & 11 & 30 & 39 & 0 & 12 & 22 & 32 & 42\\
\bottomrule\end{tabular*}\par\endgroup
\clearpage
\pdfbookmark[2]{Behnke56}{matrix-behnke56}\noindent{\color{matrixblue}\bfseries Behnke56}\hfill 100 jobs\quad 60 machines\quad $C^*=384$\par\nopagebreak
\vspace{3pt}\begingroup\fontsize{6.6}{9.9}\selectfont\setlength{\tabcolsep}{0pt}\noindent
\begin{tabular*}{\linewidth}{@{\extracolsep{\fill}}r@{\hspace{3pt}}*{5}{r}@{\hspace{3pt}}*{5}{r}@{\hspace{10pt}}r@{\hspace{3pt}}*{5}{r}@{\hspace{3pt}}*{5}{r}@{\hspace{10pt}}r@{\hspace{3pt}}*{5}{r}@{\hspace{3pt}}*{5}{r}@{\hspace{10pt}}r@{\hspace{3pt}}*{5}{r}@{\hspace{3pt}}*{5}{r}@{}}
\toprule
& \multicolumn{5}{c}{\textbf{Machine}} & \multicolumn{5}{c}{\textbf{Start time}} & & \multicolumn{5}{c}{\textbf{Machine}} & \multicolumn{5}{c}{\textbf{Start time}} & & \multicolumn{5}{c}{\textbf{Machine}} & \multicolumn{5}{c}{\textbf{Start time}} & & \multicolumn{5}{c}{\textbf{Machine}} & \multicolumn{5}{c}{\textbf{Start time}}\\
\cmidrule(lr){2-6}\cmidrule(lr){7-11}\cmidrule(lr){13-17}\cmidrule(lr){18-22}\cmidrule(lr){24-28}\cmidrule(lr){29-33}\cmidrule(lr){35-39}\cmidrule(lr){40-44}
\textbf{Job} & 1 & 2 & 3 & 4 & 5 & 1 & 2 & 3 & 4 & 5 & \textbf{Job} & 1 & 2 & 3 & 4 & 5 & 1 & 2 & 3 & 4 & 5 & \textbf{Job} & 1 & 2 & 3 & 4 & 5 & 1 & 2 & 3 & 4 & 5 & \textbf{Job} & 1 & 2 & 3 & 4 & 5 & 1 & 2 & 3 & 4 & 5\\
\midrule
\textcolor{matrixblue}{\textbf{1}} & 4 & 20 & 20 & 25 & 58 & 68 & 79 & 103 & 113 & 141 & \textcolor{matrixblue}{\textbf{26}} & 4 & 12 & 19 & 15 & 59 & 192 & 205 & 215 & 227 & 242 & \textcolor{matrixblue}{\textbf{51}} & 1 & 25 & 20 & 43 & 59 & 134 & 147 & 160 & 174 & 190 & \textcolor{matrixblue}{\textbf{76}} & 3 & 51 & 16 & 13 & 59 & 324 & 344 & 354 & 364 & 374\\
\textcolor{matrixblue}{\textbf{2}} & 3 & 23 & 46 & 23 & 57 & 305 & 324 & 335 & 347 & 362 & \textcolor{matrixblue}{\textbf{27}} & 2 & 21 & 26 & 17 & 58 & 12 & 24 & 35 & 46 & 59 & \textcolor{matrixblue}{\textbf{52}} & 2 & 5 & 36 & 23 & 57 & 284 & 296 & 314 & 335 & 351 & \textcolor{matrixblue}{\textbf{77}} & 1 & 51 & 24 & 25 & 57 & 195 & 207 & 223 & 233 & 308\\
\bottomrule\end{tabular*}\par\endgroup
\vspace{9pt}
\pdfbookmark[2]{Behnke58}{matrix-behnke58}\noindent{\color{matrixblue}\bfseries Behnke58}\hfill 100 jobs\quad 60 machines\quad $C^*=392$\par\nopagebreak
\vspace{3pt}\begingroup\fontsize{6.6}{9.9}\selectfont\setlength{\tabcolsep}{0pt}\noindent
\begin{tabular*}{\linewidth}{@{\extracolsep{\fill}}r@{\hspace{3pt}}*{5}{r}@{\hspace{3pt}}*{5}{r}@{\hspace{10pt}}r@{\hspace{3pt}}*{5}{r}@{\hspace{3pt}}*{5}{r}@{\hspace{10pt}}r@{\hspace{3pt}}*{5}{r}@{\hspace{3pt}}*{5}{r}@{\hspace{10pt}}r@{\hspace{3pt}}*{5}{r}@{\hspace{3pt}}*{5}{r}@{}}
\toprule
& \multicolumn{5}{c}{\textbf{Machine}} & \multicolumn{5}{c}{\textbf{Start time}} & & \multicolumn{5}{c}{\textbf{Machine}} & \multicolumn{5}{c}{\textbf{Start time}} & & \multicolumn{5}{c}{\textbf{Machine}} & \multicolumn{5}{c}{\textbf{Start time}} & & \multicolumn{5}{c}{\textbf{Machine}} & \multicolumn{5}{c}{\textbf{Start time}}\\
\cmidrule(lr){2-6}\cmidrule(lr){7-11}\cmidrule(lr){13-17}\cmidrule(lr){18-22}\cmidrule(lr){24-28}\cmidrule(lr){29-33}\cmidrule(lr){35-39}\cmidrule(lr){40-44}
\textbf{Job} & 1 & 2 & 3 & 4 & 5 & 1 & 2 & 3 & 4 & 5 & \textbf{Job} & 1 & 2 & 3 & 4 & 5 & 1 & 2 & 3 & 4 & 5 & \textbf{Job} & 1 & 2 & 3 & 4 & 5 & 1 & 2 & 3 & 4 & 5 & \textbf{Job} & 1 & 2 & 3 & 4 & 5 & 1 & 2 & 3 & 4 & 5\\
\midrule
\textcolor{matrixblue}{\textbf{1}} & 1 & 53 & 7 & 15 & 60 & 10 & 21 & 31 & 41 & 52 & \textcolor{matrixblue}{\textbf{26}} & 1 & 9 & 40 & 25 & 58 & 112 & 124 & 134 & 145 & 159 & \textcolor{matrixblue}{\textbf{51}} & 2 & 50 & 18 & 50 & 59 & 222 & 234 & 245 & 274 & 286 & \textcolor{matrixblue}{\textbf{76}} & 4 & 10 & 36 & 55 & 57 & 212 & 225 & 235 & 256 & 269\\
\textcolor{matrixblue}{\textbf{2}} & 1 & 32 & 21 & 43 & 60 & 285 & 306 & 316 & 332 & 361 & \textcolor{matrixblue}{\textbf{27}} & 1 & 55 & 36 & 42 & 60 & 316 & 333 & 343 & 360 & 372 & \textcolor{matrixblue}{\textbf{52}} & 4 & 23 & 18 & 31 & 58 & 10 & 21 & 31 & 41 & 55 & \textcolor{matrixblue}{\textbf{77}} & 2 & 39 & 40 & 8 & 58 & 32 & 46 & 56 & 69 & 79\\
\bottomrule\end{tabular*}\par\endgroup

\end{document}